\documentclass[lettersize,journal]{IEEEtran}
\usepackage{amsmath,amsfonts}
\usepackage{algorithm}
\usepackage{array}
\usepackage[caption=false,font=normalsize,labelfont=sf,textfont=sf]{subfig}
\usepackage{textcomp}
\usepackage{stfloats}
\usepackage{url}
\usepackage{verbatim}
\usepackage{graphicx}
\usepackage{cite}

\usepackage{mathtools}
\usepackage{bm}
\usepackage{algpseudocode}
\usepackage{booktabs}
\usepackage{threeparttable}
\usepackage{multirow}
\usepackage{makecell}

\newtheorem{remark}{Remark}
\newtheorem{definition}{Definition}
\newtheorem{lemma}{Lemma}
\newtheorem{theorem}{Theorem}
\newtheorem{corollary}{Corollary}
\newtheorem{example}{Example}

\begin{document}

\title{Model-Dependent Input Perturbation for Softmax Regression: Per-Query Differential Privacy and Random In-Context Learning}

\author{
    \IEEEauthorblockN{%
        Yilin Kang\IEEEauthorrefmark{1}\IEEEauthorrefmark{2},
        Jian Li\IEEEauthorrefmark{3}\IEEEauthorrefmark{4}\IEEEauthorrefmark{5}
        Yong Liu\IEEEauthorrefmark{6},
        and
        Jian Yang\IEEEauthorrefmark{1}\IEEEauthorrefmark{2}%
    } \\
    \IEEEauthorblockA{%
        \IEEEauthorrefmark{1}School of Engineering, Yuxi Normal University, Yuxi, China
    } \\
    \IEEEauthorblockA{%
        \IEEEauthorrefmark{2}Yunnan Key Laboratory of Smart City in Cyberspace Security, Yuxi, China
    } \\
    \IEEEauthorblockA{%
        \IEEEauthorrefmark{3}School of Artificial Intelligence, Beijing Normal University, Beijing, China
    } \\
    \IEEEauthorblockA{%
        \IEEEauthorrefmark{4}Beijing Key Laboratory of Artificial Intelligence for Education, Beijing, China
    } \\
    \IEEEauthorblockA{%
        \IEEEauthorrefmark{5}Engineering Research Center of Intelligent Technology and Educational Application, Ministry of Education, Beijing, China
    } \\
    \IEEEauthorblockA{%
        \IEEEauthorrefmark{6}Gaoling School of Artificial Intelligence, Renmin University of China, Beijing, China
    } \\
    \thanks{Corresponding author: Jian Li (email: jli@bnu.edu.cn).}
}




\maketitle

\begin{abstract}
Model-as-a-service inference is commonly applied in the field of Large Language Models (LLMs), requiring users to send input to a potentially untrusted service provider, which brings privacy concerns of the input.
Differential Privacy (DP) is the \textit{de facto} standard of privacy protection, to guarantee the aforementioned input DP, input and output (logits) perturbation methods were proposed, while the connections between them are rarely studied.
In this paper, focusing on softmax regression, the core of attention (key component of modern LLMs), we formulate Per-Query DP (PQDP) and propose Model-Dependent Input Perturbation (MDIP) method to guarantee input DP.
We prove that MDIP is equivalent to output perturbation for the model release, and simultaneously protects the transmitted input under the $d_{\mathcal{X}}$ privacy regime.
Furthermore, we connect MDIP with In-Context Learning (ICL) and propose model-dependent upper and lower label transformation bounds by introducing Jacobian, to the best of our knowledge, they are the first non-exponential upper bound without dimension, radius and perturbation magnitude assumptions and the first quantitative lower bound.
Besides, we bring randomness to traditional deterministic ICL, and analyze the distribution of label transformation, under Gaussian, Laplace, and general isotropic random noise settings.
Meanwhile, we show that the demonstration label DP, a vital problem in ICL, can be guaranteed by our proposed MDIP method, and the privacy budget can be diluted by our proposed the model-internal aggregation.
Experimental results demonstrate the equivalence between MDIP and output perturbation and the privacy property of the perturbed input, meanwhile, the results show that the model-internal aggregation provides privacy budget dilution, and validate our proposed ICL bounds under deterministic along with Gaussian, Laplace, and more general isotropic random settings.
\end{abstract}


\section{Introduction}\label{sec1}
\IEEEPARstart{I}{n} recent years, large language models (LLMs) have proven effective in tackling complex artificial intelligence (AI) tasks, including natural language processing, computer vision, etc \cite{liu2026homllm,zhang2026from,awais2025foundation}, and have demonstrated outstanding learning and reasoning abilities.
Most LLMs are built from stacked Transformer blocks \cite{geminiteam2025gemini3,openai2025gpt5}, in which \textit{attention} is the key operation \cite{vaswani2017attention}, and mathematically, single-head attention is exactly a softmax regression over the query embedding followed by a linear value map, which makes softmax regression an abstraction for studying the LLMs' inference.

Since LLMs are commonly applied as a service by providers, the model is fixed and the dataset is untouched, the input privacy over LLMs are concerned and discussed from the perspectives of Differential Privacy (DP) and cryptography \cite{amrita2026preempt,thareja2026dp,lu2025bumblebee,zhang2025secure}, in which the former is a theoretically robust tool and has become the \textit{de facto} definition of AI privacy \cite{dwork2014the}.
Meanwhile, for the fixed model, the In-Context Learning (ICL) abilities demonstrate that LLMs can generalize to new tasks based on context data \cite{qi2026dcsam,he2025in,tan2025hicl}, even without fine-tuning, existing works study the learning mechanism of ICL to understand its foundation \cite{genewein2025understanding,wang2025on,chen2025bypassing,li2024the,von2023transformers}.

Although the mathematical explanations of ICL and the input privacy of LLMs are studied, some issues remain:
First, existing input DP methods apply output or input perturbation mechanisms, in which the former alters the logits or the predictions, requiring the access to the model \cite{thareja2026dp,wu2024privacy,tang2024privacy}, and the latter perturbs raw prompts \cite{amrita2026preempt,zheng2024locally}, causing the guarantees detached from the released prediction.
Meanwhile, unlike dataset DP, random noise injected to guarantee input DP is inevitably large since the factor $1/n$ related to the dataset size disappears, although \textit{sample-and-aggregate} method is applied \cite{wu2024privacy}, the model-internal aggregation mechanism is omitted.
Besides, the connections between input perturbation and the output (logits) perturbation are not well-studied, although input perturbation naturally fits ICL, existing ICL analyses are deterministic, rely on additional assumptions, and involve exponential factors \cite{li2024the,gao2023in}, when it comes to random perturbation required by DP, the propagation of input perturbation to the model output is not characterized.

To address these problems, this paper studies the model-dependent input perturbation for softmax regression, bridges input and logits perturbations, and extends deterministic ICL to random cases.
The contributions of this paper are as follows:
\begin{itemize}
    \item We formulate Per-Query DP (PQDP), which protects a single query input against observers of the released prediction, and propose the Model-Dependent Input Perturbation (MDIP) method to guarantee PQDP.
    We prove that MDIP is equivalent to the output (logits) perturbation method and the transmitted input shares the same privacy properties with the released prediction, under cases $(\epsilon,\delta)$-PQDP for $\delta=0$ and $\delta>0$.
    \item We give a label transformation upper bound without dimension, radius, and small perturbation assumptions, and the first lower bound by introducing the structure of Jacobian.
    Meanwhile, we extend the deterministic ICL to the random setting, bring randomness to ICL via MDIP and analyze the distribution of label transformation, under different input perturbation conditions (Gaussian, Laplace, and general isotropic random noise).
    \item We demonstrate that our proposed MDIP can be applied to protect the demonstration label DP, which is an important privacy concern in ICL, and show that except for model-external aggregations (e.g., sample-and-aggregate in \cite{wu2024privacy}), the demonstration label privacy budget can be amortized through model-internal approaches, by flattening sensitivities of different members, for models such as single/multi-head attentions.
\end{itemize}

The subsequent sections of the paper are structured as follows:
Section \ref{sec2} gives a discussion on related works.
Section \ref{sec3} introduces the necessary preliminaries.
In Section \ref{sec4}, we present the MDIP method and show the equivalence between input and output perturbations via the propagation theory.
The analysis of random ICL along with the demonstration label DP are detailed in Section \ref{sec4.3}.
Section \ref{sec5} presents the experimental results.
Lastly, the paper is concluded in Section \ref{sec6}.

\section{Related Work}\label{sec2}

\subsection{Input Differential Privacy over Large Language Models}
DP has been extensively applied to protect the privacy of individuals in the dataset in the field of machine learning, by injecting random noise into the model, involving output perturbation, objective perturbation, and gradient perturbation \cite{zhang2026an,chen2025exploiting,liu2026differentially}.
However, for LLMs with fixed models, which are provided by `model-as-a-service', users give the input and obtain the result, so the input DP at inference (rather than the dataset DP) is concerned \cite{amrita2026preempt,thareja2026dp,jin2025privacy}.

To address this problem, existing works perturb the raw prompts, the intermediate embeddings, or the predicted logits \cite{thareja2026dp,amrita2026preempt,jin2025privacy,wang2026privacy,vinod2025invisibleink}, in which input-level perturbation is naturally in line with local differential privacy (LDP), requiring each user to randomize the data locally \cite{zhu2025numerical,gu2020providing}.
Although several perturbation methods are proposed, the connections between them, especially input and output perturbation mechanisms, are not well studied.

\subsection{In-Context Learning}

Input perturbation injects random noise into the input and obtains the shifted logits, which shares similar properties with ICL.
Empirical studies reveal the relations between the ICL performance and the quality of the demonstration \cite{min2022rethinking,rubin2022learning}, and theoretical studies illustrate the underlying mathematical structures by Bayesian theory, gradient descent, expressivity, meta-learning, etc \cite{zhang2025what,genewein2025understanding,chen2025bypassing,he2025in,li2024the,tarzanagh2023transformers,von2023transformers,gao2023in}.
Although theoretical studies are relatively rich, most of the output shift upper bounds rely on several assumptions such as dimension, radius, and small perturbation, and with exponential factors, and the lower bound is rarely studied.
Besides, nearly all existing analyses discuss the deterministic ICL, when it comes to the random condition introduced by the aforementioned input perturbation, existing discussions face challenges.

Meanwhile, a separate line of work focuses on DP-ICL, protecting the privacy of demonstration examples \cite{bhusal2026privacy,flemings2025differentially,wu2024privacy,tang2024privacy}.
This paper takes a different input perspective, to guarantee input DP, we propose the MDIP method, which introduces random noise to the input, the randomness affects the logits by the propagation theory.
Thus, we analyze ICL theory with randomness brought by the input perturbation, rather than where the protected object lives.
Although treating demonstration labels as the input makes our proposed MDIP applicable to guarantee the demonstration label DP (Section \ref{sec4.2}), it is an application of MDIP and an entry point for discussing the model-internal privacy budget amortization, designing a DP-ICL mechanism is not the focus of this paper.

\section{Preliminaries}\label{sec3}

\subsection{Basic Definition}
For a $d$-dimension vector $\bm{x}=[x_1,x_2,\cdots,x_d]$, define its $\ell_p$ norm as $\|\bm{x}\|_p=\big(\sum_{i=1}^{d}|x_i|^p\big)^{1/p}$, so the $\ell_2$ norm (Euclidean norm) is defined as $\|\bm{x}\|_2=\big(\sum_{i=1}^{d}|x_i|^2\big)^{1/2}$, and the $\ell_1$ norm is $\|\bm{x}\|_1=\sum_{i=1}^{d}|x_i|$, particularly, the $\ell_{\infty}$ norm (infinity norm) is $\|\bm{x}\|_{\infty}=\max_{i}|x_i|$.
For a matrix $\bm{A}\in\mathbb{R}^{k\times d}$, we use $\mathrm{rank}(\bm{A})$ to denote its rank, $\|\bm{A}\|_2$ to denote its spectral norm (the largest singular value), and $\mathrm{null}(\bm{A})=\{\bm{v}:\bm{A}\bm{v}=\bm{0}\}$ to denote its null space, the nullity is $d-\mathrm{rank}(\bm{A})$ by the rank–nullity theorem \cite{horn2012matrix}.
And we use $\bm{I}$ to denote the identity matrix, $\mathcal{O}(\cdot)$ to denote the asymptotic upper bounds throughout the paper.

\begin{definition}[Softmax \cite{martins2016from}]\label{def3.0}
    Let $\Delta^{k-1}\coloneq\{\bm{p}\in\mathbb{R}^{k}|\bm{p}\geq 0, \bm{1}^\top\bm{p}=1\}$ be the $(k-1)$-dimensional simplex (the set of vectors representing probability distributions over $k$ choices), and $\bm{\mathcal{S}}:\mathbb{R}^k\rightarrow\Delta^{k-1}$ be the softmax function, defined componentwise as:
    \begin{equation}\label{eq3.1}
        \mathcal{S}_i(q(\bm{i}))=\frac{e^{q_i}}{\sum_{j=1}^ke^{q_j}}
    \end{equation}
    for a given logits $q(\bm{i})=[q_1,q_2,\cdots,q_k]=\bm{A}\bm{i}$, where $\bm{A}\in\mathbb{R}^{k\times d}$ is a fixed weight matrix, $\bm{i}\in\mathbb{R}^{d}$ is an input, and $e$ is Euler's number, the base of the natural logarithm.
    Without ambiguity, we denote $\mathcal{S}_i(q(\bm{i}))$ by $\mathcal{S}_i$.
\end{definition}

With $\bm{\mathcal{S}}=[\mathcal{S}_1,\mathcal{S}_2,\cdots,\mathcal{S}_k]$, we denote the Jacobian by
\begin{equation}\label{eq3.4}
    J_{\mathcal{S}}(q(\bm{i}))=\frac{\partial\bm{\mathcal{S}}}{\partial q(\bm{i})}=\mathrm{diag}(\bm{\mathcal{S}})-\bm{\mathcal{S}}\bm{\mathcal{S}}^\top,
\end{equation}
abbreviated as $\bm{J}$ if there is no ambiguity, where $\mathrm{diag}(\cdot)$ denotes the diagonal matrix.
By definition, softmax is shift-invariant, which means that adding a constant to all logits does not change the output.

\begin{example}[Attention Mechanism \cite{vaswani2017attention}]\label{exa3.1}
\textit{
    Let $\bm{i}\in\mathbb{R}^d$ be the embedding of the query token (input), and $\bm{W_Q}$ be the trained query-projection matrix, then $\bm{i}$ is projected by $\bm{W_Q}$ into a query vector $\bm{Q}=\bm{W_Q}\bm{i}$.
    Then the single head attention with key matrix $\bm{K}$ can be formulated by $\mathcal{S}(q(\bm{i}))$, in which the linear logits $q(\bm{i})=\bm{K}\bm{Q}/\sqrt{d}=\bm{A}\bm{i}$, with $\bm{A}=\bm{K}\bm{W_Q}/\sqrt{d}$ (see Definition \ref{def3.0}).
    Meanwhile, the head output $\mathcal{S}(q(\bm{i}))^\top\bm{V}$ is a linear map applied after the softmax, where $\bm{V}$ is the value matrix.
    For the multi-head attention with $H$ heads, each head $h$ applies the linear logits map $q_h(\bm{i})=\bm{K_h}\bm{Q_h}/\sqrt{d}$ independently and in parallel with its own key matrix $\bm{K_h}$ and query vector $\bm{Q_h}$, which is similar to the single head case.
}
\end{example}

For probability measures $\mu,\nu$ on $\mathbb{R}^d$ with finite second moments, define the 2-Wasserstein distance \cite{castin24how,villani2009the} between them by 
\begin{equation}\label{eq3.5}
    W_2(\mu,\nu)=\left(\inf_{\pi\in\Pi(\mu,\nu)}\int\left|x-y\right|^2\mathrm{d}\pi(x,y)\right)^{1/2},
\end{equation}
where $\Pi(\mu,\nu)$ is the set of couplings between $\mu$ and $\nu$.

\subsection{(Per-Query) Differential Privacy}
Let $\mathcal{P}$ be a probability measure defined on the data space $\mathcal{Z}$ and let dataset $S=\{z_1,\cdots,z_n\}$ be independently drawn from $\mathcal{P}$.
Datasets $S,S'$ differing by at most one data instance are denoted by $S\sim S'$, called adjacent datasets.

\begin{definition}[Differential Privacy \cite{dwork2014the}]\label{def3.1}
	Algorithm $\mathcal{A}:\mathcal{Z}^n\rightarrow\mathbb{R}^p$ is ($\epsilon,\delta$)-DP if for all $S\sim S'$ and events $O\in range(\mathcal{A})$
	\begin{equation}\label{eq3.2}
		\mathbb{P}\left[\mathcal{A}(S)\in O\right]\leq e^{\epsilon}\mathbb{P}\left[\mathcal{A}(S')\in O\right]+\delta.
	\end{equation}
\end{definition}

DP requires that essentially the same distributions be drawn over any adjacent datasets, so that adversaries cannot infer whether an individual participated in the training process.
Certain types of attacks, such as attribute inference attacks, membership inference attacks, and memorization attacks, can be thwarted by DP \cite{zhang2025defending,kulynych2025unifying,backes2016membership,jayaraman2019evaluating,carlini2019the}.

To achieve DP of dataset $S$ given in Definition \ref{def3.1}, output perturbation, objective perturbation, gradient perturbation, and input perturbation methods are designed \cite{liu2026differentially,chen2025exploiting,duan2025analyzing,gao2026a,fukuchi2017differentially}.
However, in the scenarios such as ICL, dataset $S$ and the trained model $\mathcal{A}(S)$ are fixed, and what is of concern is the privacy of the individual query (input).

Let $\mathcal{X}$ be the input space, let $q:\mathcal{X}\rightarrow\mathbb{R}^{k}$ be the logits query of the fixed model $\mathcal{A}(S)$, i.e., $q(\bm{i})=\mathcal{A}(S)(\bm{i})$ for an input $\bm{i}$.
Then for the fixed model $\mathcal{A}(S)$, we propose the Per-Query DP (PQDP).
Here, we fix the adjacent relation $\bm{i}\sim\bm{i'}$ iff $\|\bm{i}-\bm{i'}\|_2\leq\Delta_{\bm{i}}$.

\begin{definition}[Per-Query Differential Privacy]\label{def3.2}
    Let $\mathcal{M}:\mathcal{X}\rightarrow O$ be a randomized mechanism, if for every adjacent input $\bm{i},\bm{i'}\in\mathcal{X}$ and output $\bm{o}\in O$,
    \begin{equation}\label{eq3.3}
        \mathbb{P}\left[\mathcal{M}(\bm{i})=\bm{o}\right]\leq e^{\epsilon}\mathbb{P}\left[\mathcal{M}(\bm{i'})=\bm{o}\right]+\delta,
    \end{equation}
    then $\mathcal{M}$ is $(\epsilon,\delta)$-PQDP, if $\delta=0$, we call it $\epsilon$-PQDP.
\end{definition}

\begin{remark}\label{rem3.1}
\textit{
    The concept of PQDP given in Definition \ref{def3.2} is similar to LDP \cite{zhu2025numerical,gu2020providing}, since they share the same per-input guarantee form: both PQDP and LDP protect a single input record.
    The difference is that LDP protects \textbf{the data record at collection}, where participants perturb data locally rather than sending the original data to the data server, so that LDP provides provable data privacy even when the data server is untrusted.
    PQDP, by contrast, protects \textbf{the query input at inference}, it perturbs the prediction (logits) of the model before release, and the guarantee concerns the query input against observers of the released prediction.
}
\end{remark}

\section{Per-Query Differential Privacy with Model-Dependent Input Perturbation}\label{sec4}

To achieve PQDP, output perturbation is a fundamental method, injecting random noise to the logits $q(\cdot)$.

\begin{lemma}[Output Perturbation PQDP]\label{lem4.1}
    For the logits query $q(\cdot)$, denote its $\ell_1,\ell_2$-sensitivity by $\Delta_1=\sup_{i\sim i'}\|q(\bm{i})-q(\bm{i'})\|_1,\Delta_2=\sup_{i\sim i'}\|q(\bm{i})-q(\bm{i'})\|_2$, respectively.
    
    (a) Laplace Mechanism ($\epsilon$-PQDP) \cite{dwork2014the}: Let $\lambda=\Delta_1/\epsilon$, then $\mathcal{M}_L(\bm{i})=\mathcal{S}(q(\bm{i})+\bm{b})$ with $\bm{b}\sim Lap(\lambda)$ satisfies $\epsilon$-PQDP, where $Lap(\lambda)$ denotes the Laplace distribution with parameter $\lambda$, and each dimension of $\bm{b}$ are sampled independently.

    (b) Gaussian Mechanism ($(\epsilon,\delta)$-PQDP) \cite{balle2018improving}: For a fixed noise scale $\sigma>0$, the mechanism $\mathcal{M}_G(\bm{i})=\mathcal{S}(q(\bm{i})+\bm{b})$ with Gaussian random noise $\bm{b}\sim \mathcal{N}(0,\sigma^2\bm{I})$ satisfies $(\epsilon,\delta)$-PQDP for every $\epsilon>0$ with
    \begin{equation}\label{eq4.1}
        \delta=\Phi\left(\frac{\Delta_2}{2\sigma}-\frac{\epsilon\sigma}{\Delta_2}\right)-e^{\epsilon}\Phi\left(-\frac{\Delta_2}{2\sigma}-\frac{\epsilon\sigma}{\Delta_2}\right),
    \end{equation}
    where $\Phi(\cdot)$ is the Cumulative Distribution Function (CDF) of the standard univariate Gaussian distribution.
\end{lemma}

The proof of Lemma \ref{lem4.1} can be easily extended from \cite{dwork2014the} (Laplace Mechanism) and \cite{balle2018improving} (Gaussian Mechanism), with the post-processing property of DP \cite{dwork2014the}.
Besides, although Gaussian mechanism for $(\epsilon,\delta)$-DP is also proposed by \cite{dwork2014the}, we apply the one with tighter noise scale \cite{balle2018improving} in this paper.

Although Lemma \ref{lem4.1} gives PQDP guarantees, there are still some problems.
First, output perturbation protects the input only when the server (model deployer) is trusted since the original query is sent to the server, however, the server is untrusted in some cases. Therefore, from the perspective of LDP, the original input must be perturbed before being sent to the server in order to reduce the exposure risk of the raw input.
Second, in the \textbf{model-as-a-service} pipeline, particularly in on-device or edge settings, if the model is a frozen third-party black box with unreadable logits, it is difficult to inject random noise into $q(\bm{i})$.

To address the problems mentioned above, this paper focuses on softmax regression and proposes a Model-Dependent Input Perturbation (MDIP) method that injects random noise into the raw input to guarantee PQDP for softmax regression, as shown in Algorithm \ref{alg4.1}\footnote{Multi-layer attention is discussed in Appendix \ref{secA}.}.

\begin{figure}[!t]
\begin{algorithm}[H]
    \caption{Model-Dependent Input Perturbation for Softmax Regression}
    \label{alg4.1}
    \begin{algorithmic}[1]
        \Require Query input $\bm{i}$; fixed model with logits $q(\bm{i})=\bm{A}\bm{i}$; privacy budgets $\epsilon,\delta$
        \Ensure Perturbed input $\bm{i_p}$, output $\mathcal{S}(q(\bm{i_p}))$
        \If{$\bm{A}$ is full row rank}
            \State $\bm{L}\leftarrow \bm{A}^\top(\bm{A}\bm{A}^\top)^{-1}$
        \Else
            \State $\bm{L}\leftarrow \bm{A}^\top(\bm{A}\bm{A}^\top)^{+}$, where $+$ is the Moore–Penrose pseudoinverse notation
        \EndIf
        \If{$\delta=0$}
            \State Sample $\bm{b}\sim Lap(\sqrt{2}\lambda)$ with $\lambda$ given in Lemma \ref{lem4.1} (a)
            \State Sample $\bm{\beta_n}$ with probability density function (PDF)
            \begin{equation}\label{alg4.1:eq1}
                p(\bm{\beta_n})=\frac{\Gamma(d_n/2)}{2\pi^{d_n/2}\tau^{d_n}\Gamma(d_n)}e^{-\|\bm{\beta_n}\|_2/\tau}
            \end{equation}
            on the null space $\mathrm{null}(\bm{A})$, where $\Gamma(\cdot)$ is the Gamma function, $d_n$ is the nullity of $\bm{A}$, and $\tau=\sqrt{2}\Delta_{\bm{i}}/\epsilon$
        \ElsIf{$\delta>0$}
            \State Sample $\bm{b}\sim\mathcal{N}(0,\sigma^2\bm{I})$ with $\sigma$ given in Lemma \ref{lem4.1} (b)
            \State Sample $\bm{\beta_n}\sim\mathcal{N}\left(0,\tau^2(\bm{I}-\bm{L}\bm{A})\right)$, $\tau=\sigma/\|\bm{A}\|_2$
        \EndIf
        \State $\bm{\beta}\leftarrow \bm{L}\bm{b}$
        \State $\bm{i_p}\leftarrow\bm{i}+\bm{\beta}+\bm{\beta_n}$
        \State Compute the model output $\mathcal{S}(q(\bm{i_p}))$
        \State \Return $\bm{i_p}$ and $\mathcal{S}(q(\bm{i_p}))$
    \end{algorithmic}
\end{algorithm}
\end{figure}

\begin{theorem}\label{the4.1}
    Algorithm \ref{alg4.1} guarantees $(\epsilon,\delta)$-PQDP.
\end{theorem}

\begin{IEEEproof}
    We decompose the input coordinates orthogonally into $\mathrm{range}(\bm{A}^\top)$ and $\mathrm{null}(\bm{A})$.
    
    For $\mathrm{range}(\bm{A}^\top)$, we divide the proof into two parts.
    
    Part (a): $\bm{A}$ is full row rank.
    
    In this case, we show that the input perturbation method is equivalent to the output perturbation given in Lemma \ref{lem4.1}, i.e., 
    \begin{equation}\label{proof:the4.1:eq1}
        \mathcal{S}(q(\bm{i}+\bm{\beta}+\bm{\beta_n}))=\mathcal{S}(q(\bm{i})+\bm{b}).
    \end{equation}
    
    First, with $q(\bm{i})=\bm{A}\bm{i}$, we have
    \begin{equation}\label{proof:the4.1:eq2}
    \begin{aligned}
         q(\bm{i}+\bm{\beta}+\bm{\beta_n})&=\bm{A}\left(\bm{i}+\bm{\beta}\right) \\
         &=\bm{A}\bm{i}+\bm{A}\bm{\beta}+\bm{A}\bm{\beta_n} \\
         &=q(\bm{i})+\bm{A}\bm{\beta}+\bm{A}\bm{\beta_n} \\
         &=q(\bm{i})+\bm{A}\bm{L}\bm{b},
    \end{aligned}
    \end{equation}
    the last equation holds since $\bm{A}\bm{\beta_n}=\bm{0}$ by definition.

    With $\bm{L}=\bm{A}^\top(\bm{A}\bm{A}^\top)^{-1}$, we have
    \begin{equation}\label{proof:the4.1:eq3}
    \begin{aligned}
         \bm{A}\bm{L}=(\bm{A}\bm{A}^\top)(\bm{A}\bm{A}^\top)^{-1}=\bm{I}.
    \end{aligned}
    \end{equation}

    Plugging (\ref{proof:the4.1:eq3}) back to (\ref{proof:the4.1:eq2}), we have
    \begin{equation}\label{proof:the4.1:eq4}
        q(\bm{i}+\bm{\beta}+\bm{\beta_n})=q(\bm{i})+\bm{b}.
    \end{equation}

    Part (b): $\bm{A}$ is rank-deficient.
    
    In this case, the Moore-Penrose relaxation is applied.
    Let $\bm{A}^{+}=\bm{V}\bm{\Sigma}^{+}\bm{U}^\top$ be the Moore-Penrose pseudoinverse built from the thin SVD \cite{golub2013matrix} $\bm{A}=\bm{U}\bm{\Sigma}\bm{V}^\top$ with $\bm{\Sigma}=\mathrm{diag}(s_1,s_2,\cdots,s_r)$, in which $r=\mathrm{rank}(\bm{A})$.
    Construct $\bm{\Sigma}^{+}=\mathrm{diag}(s_1^{-1},s_2^{-1},\cdots,s_r^{-1})$, we have \cite{penrose1955a,horn2012matrix}
    \begin{equation}\label{proof:the4.1:eq5}
        \bm{A}^{+}=\bm{A}^\top(\bm{A}\bm{A}^\top)^{+}.
    \end{equation}

    Then, with $q(\bm{i})=\bm{A}\bm{i}$ and equation (\ref{proof:the4.1:eq5}), we have
    \begin{equation}\label{proof:the4.1:eq6}
    \begin{aligned}
        q(\bm{i}+\bm{\beta}+\bm{\beta_n})&=\bm{A}\left(\bm{i}+\bm{\beta}+\bm{\beta_n}\right) \\
        &=q(\bm{i})+\bm{A}\bm{A}^{+}\bm{b},
    \end{aligned}
    \end{equation}
    the last equation holds since $\bm{A}\bm{\beta_n}=\bm{0}$.

    By designing a deterministic function $\mathcal{P}(\bm{v})=\bm{A}\bm{A}^{+}\bm{v}$ independent of $\bm{i}$, we have
    \begin{equation}\label{proof:the4.1:eq7}
    \begin{aligned}
        \mathcal{P}(q(\bm{i})+\bm{b})&=\bm{A}\bm{A}^{+}(\bm{A}\bm{i}+\bm{b}) \\
        &=\bm{A}\bm{A}^{+}\bm{A}\bm{i}+\bm{A}\bm{A}^{+}\bm{b} \\
        &=\bm{A}\bm{i}+\bm{A}\bm{A}^{+}\bm{b} \\
        &=q(\bm{i})+\bm{A}\bm{A}^{+}\bm{b},
    \end{aligned}
    \end{equation}
    in which the third equality holds since $\bm{A}\bm{A}^{+}$ is the orthogonal projection onto $\mathrm{range}(\bm{A})$, deriving $\bm{A}\bm{A}^{+}\bm{A}=\bm{A}$ \cite{penrose1955a}.

    Thus, we have
    \begin{equation}\label{proof:the4.1:eq8}
        \mathcal{S}(q(\bm{i}+\bm{\beta}+\bm{\beta_n}))=\mathcal{S}(q(\bm{i})+\bm{A}\bm{A}^{+}\bm{b})=\mathcal{S}(\mathcal{P}(q(\bm{i})+\bm{b})).
    \end{equation}
    
    So, with the post-processing property and Lemma \ref{lem4.1}, $\mathcal{S}(q(\bm{i}+\bm{\beta}+\bm{\beta_n}))$ is PQDP.
    
    For $\mathrm{null}(\bm{A})$, the discussion is divided into cases $\delta=0$ and $\delta>0$.

    Part (a): $\delta=0$.

    We use $\bm{v}=\bm{i}-\bm{i'}$ to denote the difference between adjacent inputs, and decompose $\bm{v}=\bm{v_r}+\bm{v_n}$, in which $\bm{v_r}\in\mathrm{range}(\bm{A}^\top)$, $\bm{v_n}\in\mathrm{null}(\bm{A})$.
    Without loss of generality, we have $\|\bm{v_r}\|_2=c_1\Delta_{\bm{i}}$, $\|\bm{v_n}\|_2=c_2\Delta_{\bm{i}}$ for some constants $c_1,c_2$ with $c_1^2+c_2^2\leq 1$.
    Meanwhile, we divide $\epsilon=\epsilon_1+\epsilon_2$, in which privacy budgets $\epsilon_1,\epsilon_2$ are for $\mathrm{range}(\bm{A}^\top)$ and $\mathrm{null}(\bm{A})$, respectively.
    Moreover, the transmitted vector is decomposed into $\bm{z_r}\in\mathrm{range}(\bm{A}^\top)$ and $\bm{z_n}\in\mathrm{null}(\bm{A})$, correspondingly.

    Since the random noises injected into $\bm{z_r}$ and $\bm{z_n}$ are disjoint and independent, for the PDF of $\bm{z_r},\bm{z_n}$ over $\bm{i}$, we have 
    \begin{equation}\label{proof:the4.1:eq11}
        \ln\frac{p_{\bm{i}}(\bm{z_r},\bm{z_n})}{p_{\bm{i'}}(\bm{z_r},\bm{z_n})}=\ln\frac{p_{\bm{i},1}(\bm{z_r})}{p_{\bm{i'},1}(\bm{z_r})}+\ln\frac{p_{\bm{i},2}(\bm{z_n})}{p_{\bm{i'},2}(\bm{z_n})}.
    \end{equation}

    Via Lemma \ref{lem4.1} and the proof given above, it is easy to follow that ($\epsilon_1=\Delta_1/(\sqrt{2}\lambda)$)-PQDP can be guaranteed by $\bm{\beta}$, so we come to $\mathrm{null}(\bm{A})$ in the following.

    With $\bm{\beta_n}$ given in (\ref{alg4.1:eq1}), we have the PDF at $\bm{z_n}$
    \begin{equation}\label{proof:the4.1:eq12}
        p_{\bm{i},2}(\bm{z_n})=C\cdot e^{-\|\bm{z_n}-(\bm{I}-\bm{L}\bm{A})\bm{i}\|_2/\tau}.
    \end{equation}

    For adjacent $\bm{i}\sim\bm{i'}$, we have
    \begin{equation}\label{proof:the4.1:eq13}
    \begin{aligned}
        &\left|\ln\frac{p_{\bm{i},2}(\bm{z_n})}{p_{\bm{i'},2}(\bm{z_n})}\right| \\
        =&\left|\frac{\|\bm{z_n}-(\bm{I}-\bm{L}\bm{A})\bm{i'}\|_2-\|\bm{z_n}-(\bm{I}-\bm{L}\bm{A})\bm{i}\|_2}{\tau}\right| \\
        \leq&\frac{\|(\bm{I}-\bm{L}\bm{A})(\bm{i}-\bm{i'})\|_2}{\tau} \\
        \leq&\frac{\Delta_{\bm{i}}}{\tau},
    \end{aligned}
    \end{equation}
    where the last inequality holds since $\bm{L}\bm{A}$ is the orthogonal projection onto $\mathrm{range}(\bm{A}^\top)$.

    Plugging $\tau=\sqrt{2}\Delta_{\bm{i}}/\epsilon$ back into (\ref{proof:the4.1:eq13}), ($\epsilon_2=\epsilon/\sqrt{2}$)-DP is guaranteed by Definition \ref{def3.1} and \ref{def3.2}.

    By the summation law given in (\ref{proof:the4.1:eq11}), ($c_1\cdot\epsilon_1+c_2\cdot\epsilon_2$)-DP can be guaranteed over the transmitted vector, then via the Cauchy-Schwarz inequality, for $c_1^2+c_2^2\leq 1$, we have
    \begin{equation}\label{proof:the4.1:eq14}
        c_1\cdot\epsilon_1+c_2\cdot\epsilon_2\leq\sqrt{\epsilon_1^2+\epsilon_2^2}.
    \end{equation}

    Then with $\lambda=\Delta_1/\epsilon$ given in Lemma \ref{lem4.1}, we have $\epsilon_1=\epsilon_2=\epsilon/\sqrt{2}$.
    Taking this back into (\ref{proof:the4.1:eq14}), the transmitted vector shares the same privacy budget as the release.

    Part (b): $\delta>0$.
    
    We use the generalized $\ell_2$-sensitivity: Mahalanobis sensitivity \cite{deng2026divergence,li2010optimizing} to align the scale of the injected random noise in $\mathrm{null}(\bm{A})$ and $\mathrm{range}(\bm{A}^\top)$.

    For $\bm{\beta_n}\sim\mathcal{N}\left(0,\tau^2(\bm{I}-\bm{L}\bm{A})\right)$, we have
    \begin{equation}\label{proof:the4.1:eq9}
        \sup_{\|\bm{i}-\bm{i'}\|_2\leq\Delta_{\bm{i}}}\frac{\|(\bm{I}-\bm{L}\bm{A})(\bm{i}-\bm{i'})\|_2}{\tau}=\frac{\Delta_{\bm{i}}}{\tau}
    \end{equation}
    since $\bm{L}\bm{A}$ is the orthogonal projection onto $\mathrm{range}(\bm{A}^\top)$.

    Then, with $\tau=\sigma/\|\bm{A}\|_2$, (\ref{proof:the4.1:eq9}) comes to
    \begin{equation}\label{proof:the4.1:eq10}
        \frac{\|\bm{A}\|_2\Delta_{\bm{i}}}{\sigma}=\frac{\Delta_2}{\sigma},
    \end{equation}
    which is the same as in $\mathrm{range}(\bm{A}^\top)$, leading the transmitted vector $\bm{i_p}$ has Mahalanobis sensitivity $\Delta_2/\sigma$, so that both the release and the transmitted vector follow the same privacy curve given in Lemma \ref{lem4.1} (b), which completes the proof.
\end{IEEEproof}

\begin{remark}\label{rem4.1}
\textit{
    In Algorithm \ref{alg4.1}, random noise $\bm{\beta}$ and $\bm{\beta_n}$ are injected into $\mathrm{range}(\bm{A}^\top)$ and $\mathrm{null}(A)$, respectively.
    The former guarantees PQDP for the release, and these two terms jointly protect the transmitted vector as private as the release (similar to $d_\mathcal{X}$ privacy \cite{chatzikokolakis2013broadening}), since otherwise the null space coordinates leak in clear.
    More detailed, let $\mathcal{M}(\bm{i})=\bm{i_p}$, it is easy to follow that if $\delta>0$, $\mathcal{M}(\bm{i})$ is $(\epsilon,\delta(\epsilon))$-DP with exactly the same curve as the logits perturbation mechanism.
    Otherwise, if $\delta=0$, $\sqrt{2}\epsilon$-DP is guaranteed for the transmitted vector.
}
\end{remark}

\begin{remark}\label{rem4.2}
\textit{
    In the proof of Theorem \ref{the4.1}, for $\bm{\beta_n}$ in the case $\delta=0$, the exponent term $e^{-\|\bm{\beta_n}\|_2/\tau}$ provides the privacy, and the constant term before $e$ has no contribution to the privacy guarantee, here we explain the constant $c=\Gamma(d_n/2)/(2\pi^{d_n/2}\tau^{d_n}\Gamma(d_n))$.
    First, we have
    \begin{equation}\label{rem4.2:eq1}
        \int_{\mathrm{null}(\bm{A})}p(\bm{\beta_n})\mathrm{d}\bm{\beta_n}=1,
    \end{equation}
    which derives
    \begin{equation}\label{rem4.2:eq2}
        c=\frac{1}{\int_{\mathrm{null}(\bm{A})}e^{-\|\bm{\beta_n}\|_2/\tau}}\mathrm{d}\bm{\beta_n}.
    \end{equation}
    With the $m$-dimensional unit sphere surface $2\pi^{m/2}/\Gamma(m/2)$ and the radius integral $\tau^m\Gamma(m)$ \cite{folland1999real,zhao2022a}, we have the 
    \begin{equation}\label{rem4.2:eq3}
        \int=\frac{2\pi^{m/2}\tau^m\Gamma(m)}{\Gamma(m/2)}
    \end{equation}
    in (\ref{rem4.2:eq2}).
    As a result, replacing $m$ by the nullity of $\bm{A}$, $d_n$, we take the constant term given in (\ref{alg4.1:eq1}).
}
\end{remark}

Now we focus on $\bm{\beta}$.
In Algorithm \ref{alg4.1}, we first draw $\bm{b}$ from the distribution given by output perturbation and then scale it to the input level by the factor $\bm{L}$.
In the $\delta>0$ case, it is easy to follow that this is equivalent to directly sampling input-level random noise and then adding it to the input $\bm{i}$, the input-level Gaussian random noise
\begin{equation}\label{eq4.2}
\begin{aligned}    \bm{\beta}&\sim\mathcal{N}\left(0,\sigma^2\bm{A}^\top\left(\left(\bm{A}\bm{A}^\top\right)^{+}\right)^{2}\bm{A}\right) \\
&=\mathcal{N}\left(0,\sigma^2\bm{V}\left(\bm{\Sigma}^{-1}\right)^{2}\bm{V}^\top\right).
\end{aligned}
\end{equation}

However, for the $\delta=0$ case, the input-level random noise is more difficult to state since Laplace distribution is not closed under linear transformations, thus, we use the PDF over $\bm{v}\in \mathrm{range}(\bm{A}^\top)$ to show it:
If $\bm{A}$ is full row rank, the PDF is
\begin{equation}\label{eq4.3}
    p_{\beta}(\bm{v})=(2\lambda)^{-k}\mathrm{det}\left(\bm{A}\bm{A}^\top\right)^{1/2}\mathrm{exp}\left(\frac{-\|\bm{A}\bm{v}\|_1}{\lambda}\right),
\end{equation}
where $\mathrm{det}(\cdot)$ is the determinant.
    
If $\bm{A}$ is rank-deficient, there is no closed form,
\begin{equation}\label{eq4.4}
    p_{\beta}(\bm{v})=\left(\prod_{i=1}^{r}s_i\right)\int_{\mathrm{range}(\bm{A})^{\perp}} p_{\bm{b}}\left(\bm{A}\bm{v}+\bm{w}\right)\mathrm{d}\bm{w},
\end{equation}
where $^{\perp}$ is the orthogonal complement notation, $p_{\bm{b}}(\cdot)$ is the PDF of $\bm{b}$ given in Algorithm \ref{alg4.1}, and $s_i$ is the same as in the proof of Theorem \ref{the4.1} part (b).

\begin{remark}\label{rem4.3}
\textit{
    Although these two sampling methods are equivalent, the cost is different.
    In the case $\delta>0$, if we first sample the $k$-dimension $\bm{b}$ and then scale it to $\bm{\beta}$, $\bm{U},\bm{V},\bm{\Sigma}$ are needed, the time complexity to compute $\bm{A}^\top(\bm{A}\bm{A}^\top)^{+}\bm{b}=\bm{V}\bm{\Sigma}^{-1}(\bm{U}^\top\bm{b})$ is $\mathcal{O}(kr+dr)$, the former $\mathcal{O}(kr)$ comes from $\bm{U}^\top\bm{b}$ and the latter $\mathcal{O}(dr)$ comes from $\bm{V}\bm{\Sigma}^{-1}(\cdot)$.
    However, if we directly sample the $r$-dimension $\bm{\beta'}\sim\mathcal{N}(0,\sigma^2\bm{I})$, then the same $d$-dimension $\bm{\beta}$ as in (\ref{eq4.2}) is achieved via $\bm{\beta}=\bm{V}\bm{\Sigma}^{-1}\bm{\beta'}$, in the rank-deficient case such as LLMs, $r<k$, and only $\bm{V},\bm{\Sigma}$ are needed, the time complexity is $\mathcal{O}(dr)$, which is better since $\bm{U}^\top\bm{b}$ is bypassed.
    In contrast, when it comes to the case $\delta=0$, there is no closed-form sampler on $\bm{\beta}$ since Laplace distribution is not closed under linear transformations, $\bm{\beta}=\bm{L}\bm{b}$ follows a `mixed Laplace' distribution without a simple sampling formula.
    Therefore, directly sampling $\bm{\beta}$ requires rejection sampling or Markov Chain Monte Carlo (MCMC) methods \cite{lorek2025lectures}, which is more expensive than first sampling $\bm{b}$ and then scaling it to $\bm{\beta}$.
}
\end{remark}

In Algorithm \ref{alg4.1}, we discuss the \textit{isotropic random noise}, actually, $\bm{b}$ can be non-isotropic to reduce the injected random noise and the utility can be further improved \cite{chanyaswad2018mvg,phan2019heterogeneous}.
On the other hand, the propagation theory is bidirectional, which means that input and output perturbations can be transformed between each other via our proposed theory, some examples can be found in Table \ref{tab0}, in which the first three lines are forward and the last line is backward.
The `position' and the `original perturbation' columns respectively show the position and the distribution of the injected random noise to guarantee the query-level DP given by existing works, and the `transformed perturbation' column demonstrates the transformed distribution via the propagation theory given in this paper.

\begin{table*}[t]
  \centering
  \begin{threeparttable}
  \caption{Propagation theory between input and output perturbations.}
  \label{tab0}
  \begin{tabular}{cccc}
  \toprule
  & position & original perturbation & transformed perturbation \\
  \midrule
  \cite{du2023dp} & input (sentence) & $\mathcal{N}(0,\sigma^2\bm{I})$ & $\mathcal{N}(0,\sigma^2\bm{A}\bm{A}^\top)$ \\
  \addlinespace[4pt]
  \cite{lyu2020differentially} & input (sentence) & Per-element $\mathrm{Lap}(0,1/\epsilon)$ & Weighted summation of independent Laplace with $\mathbb{E}=\bm{0}$, $\mathrm{Cov}=\frac{2}{\epsilon^2}\bm{A}\bm{A}^\top$ \\
  \addlinespace[4pt]
  \cite{mai2024split,cheng2025remoterag} & input (token/sentence) & Multivariate Laplace $\Gamma(d,\frac{1}{\epsilon})$ \tnote{1} & Variance-Gamma with $\mathbb{E}=\bm{0}$, $\mathrm{Cov}=\frac{d+1}{\epsilon^2}\bm{A}\bm{A}^\top$ \\
  \addlinespace[4pt]
  \cite{razeghi2026scoreshield} & output (logits) & $\mathcal{N}(0,\sigma^2\bm{I})$ & $\mathcal{N}(0,\sigma^2(\bm{A}^\top\bm{A})^{+})$ \\
  \bottomrule
  \end{tabular}
  \begin{tablenotes}[flushleft]
  \footnotesize
  \item[1] $d$ is the dimension of word/sentence embedding.
  \end{tablenotes}
  \end{threeparttable}
\end{table*}

\section{Random In-Context Learning}\label{sec4.3}
In section \ref{sec4}, we have discussed that for input perturbation, a fixed model is all needed, the property naturally fits ICL.
ICL is concerned with variations in the output distribution caused by input perturbation \cite{li2024the}, in the softmax regression discussed in this paper, it can be formulated as
\begin{equation}\label{eq4.12}
    \bm{v}_o=\mathcal{S}(q(\bm{i}+\mathrm{d}\bm{i}))-\mathcal{S}(q(\bm{i})),
\end{equation}
where $\mathrm{d}\bm{i}$ denotes the perturbation applied to the input.
In the DP setting discussed in Algorithm \ref{alg4.1}, $\bm{v}_o$ is the shift in the output induced by noise addition over input.
Existing work over ICL focuses on deterministic $\mathrm{d}\bm{i}$, however, $\bm{\beta}+\bm{\beta}_n$ in Algorithm \ref{alg4.1} contains randomness.
In this section, we begin with the deterministic perturbation analysis, and then extend it to random variables.

For any input $\bm{i}$ and logits perturbation $\mathrm{d}\bm{q}$, if taking $\bm{\Delta A}=\mathrm{d}\bm{q}\bm{i}^\top/\|\bm{i}\|_2^2$, then $\mathcal{S}((\bm{A}+\bm{\Delta A})\bm{i})=\mathcal{S}(q(\bm{i})+\mathrm{d}\bm{q})$, which demonstrates that input perturbation $\bm{\eta}$, context lift $\bm{\Delta A}$ given here, and the logits perturbation $\mathrm{d}\bm{q}$ are equivalent.
Without loss of generality, most of the discussions are from the perspective of $\mathrm{d}\bm{q}$ in the following.

\subsection{Deterministic Case}

\begin{theorem}\label{the4.2}
    For softmax regression, given an input $\bm{i}$, query $q(\bm{i})$, the input perturbation $\bm{\eta}$ and the logits perturbation $\mathrm{d}\bm{q}$, the output perturbation $\bm{v}_o$ caused by $\bm{\eta}$ has
    
    (a) Upper bound:
    \begin{equation}\label{eq4.13}
        \|\bm{v}_o\|_2\leq\frac{1}{2}\|\mathrm{d}\bm{q}\|_2\leq\frac{1}{2}\|\bm{A}\|_2\|\bm{\eta}\|_2.
    \end{equation}
    
    (b) Lower bound:
    \begin{equation}\label{eq4.14}
        \|\bm{v}_o\|_2\geq\min_i\mathcal{S}_i(q(\bm{i}))\|P_{\bm{1}^\perp}\mathrm{d}\bm{q}\|_2-\frac{L}{2}\|\mathrm{d}\bm{q}\|_2^2,
    \end{equation}
    in which $P_{\bm{1}^\perp}=\bm{I}-\frac{1}{n}\bm{1}\bm{1}^\top$ and $L$ is the smoothness constant of softmax regression.
\end{theorem}

\begin{IEEEproof}
    We begin with part (a).
    
    Via Fundamental Theorem of Calculus, we have
    \begin{equation}\label{proof:the4.2:eq1}
    \begin{aligned}
        \bm{v}_o&=\mathcal{S}(q(\bm{i})+\mathrm{d}\bm{q})-\mathcal{S}(q(\bm{i})) \\
        &=\int_{q(\bm{i})}^{q(\bm{i})+\mathrm{d}\bm{q}}J_\mathcal{S}(\bm{z})\mathrm{d}\bm{z}.
    \end{aligned}
    \end{equation}

    Thus,
    \begin{equation}\label{proof:the4.2:eq2}
        \|\bm{v}_o\|_2\leq\|\mathrm{d}\bm{q}\|_2\cdot\sup_z\|J_\mathcal{S}(z)\|_2\leq\frac{1}{2}\|\mathrm{d}\bm{q}\|_2,
    \end{equation}
    where the last inequality holds due to the $\frac{1}{2}$-Lipschitz property of softmax \cite{nair2026softmax}.

    Plugging $\mathrm{d}\bm{q}=q(\bm{i}+\bm{\eta})-q(\bm{i})=\bm{A}\bm{\eta}$ back into (\ref{proof:the4.2:eq2}), part (a) completes.

    Then we comes to part (b).

    With Taylor expansion, we have
    \begin{equation}\label{proof:the4.2:eq3}
    \begin{aligned}
        \bm{v}_o&=\mathcal{S}(q(\bm{i})+\mathrm{d}\bm{q})-\mathcal{S}(q(\bm{i})) \\
        &=\bm{J}\mathrm{d}\bm{q}+\bm{r}
    \end{aligned}
    \end{equation}
    with remainder $\|\bm{r}\|_2\leq\frac{L}{2}\|\mathrm{d}\bm{q}\|_2^2$, where $L$ is the smoothness constant.

    By the triangle inequality, we have
    \begin{equation}\label{proof:the4.2:eq4}
        \|\bm{v}_o\|_2\geq\|\bm{J}\mathrm{d}\bm{q}\|_2-\|\bm{r}\|_2\geq\|\bm{J}\mathrm{d}\bm{q}\|_2-\frac{L}{2}\|\mathrm{d}\bm{q}\|_2^2.
    \end{equation}

    For a vector $\bm{a}$, we consider the $i$-th term of $\bm{J}\bm{a}$, denoted by
    \begin{equation}\label{proof:the4.2:eq5}
        [\bm{J}\bm{a}]_i=\mathcal{S}_i(a_i-\langle\bm{\mathcal{S}},\bm{a}\rangle),
    \end{equation}
    where $a_i$ is the $i$-th element of $\bm{a}$.

    Since $\mathcal{S}_i>0$, $\bm{J}\bm{a}=\bm{0}$ is equivalent to $a_1,a_2,\cdots,a_k=\langle\bm{\mathcal{S}},\bm{a}\rangle$, which means that $\rm{null}(\bm{J})=\{c\bm{1}\}$ for any constant $c$ by the shift invariance of softmax.

    Thus, decomposing $\mathrm{d}\bm{q}$ orthogonally, we have
    \begin{equation}\label{proof:the4.2:eq6}
    \begin{aligned}
        \bm{J}\mathrm{d}\bm{q}&=\bm{J}\left(P_{\bm{1}^\perp}\mathrm{d}\bm{q}+\frac{1}{n}\bm{1}\bm{1}^\top\mathrm{d}\bm{q}\right) \\
        &=\bm{J}P_{\bm{1}^\perp}\mathrm{d}\bm{q}+\bm{J}\underbrace{\frac{1}{n}\bm{1}\bm{1}^\top\mathrm{d}\bm{q}}_{\in\mathrm{null}(\bm{J})} \\
        &=\bm{J}P_{\bm{1}^\perp}\mathrm{d}\bm{q}.
    \end{aligned}
    \end{equation}

    Meanwhile, for $\bm{J}=\mathrm{diag}(\bm{\mathcal{S}})-\bm{\mathcal{S}}\bm{\mathcal{S}}^\top$, a rank-one perturbation of the diagonal matrix $\mathrm{diag}(\bm{\mathcal{S}})$, by Cauchy's eigenvalue interlacing theorem \cite{horn2012matrix}, we have $0=\mu_1\leq\mathcal{S}_{(1)}\leq\mu_2\leq\mathcal{S}_{(2)}\leq\cdots\leq\mu_k\leq\mathcal{S}_{(k)}$, where $\mu_i$ are the sorted eigenvalues and $\mathcal{S}_{(i)}$ are sorted elements in $\bm{\mathcal{S}}$.

    Let $\mathcal{E}^+_{\mathrm{min}}(\bm{J})=\mu_2$, then with (\ref{proof:the4.2:eq6}), we have
    \begin{equation}\label{proof:the4.2:eq7}
    \begin{aligned}
        \|\bm{J}\mathrm{d}\bm{q}\|_2&=\|\bm{J}P_{\bm{1}^\perp}\mathrm{d}\bm{q}\|_2 \\
        &\geq\mathcal{E}^+_{\mathrm{min}}(\bm{J})\|P_{\bm{1}^\perp}\mathrm{d}\bm{q}\|_2 \\
        &\geq\min_i\mathcal{S}_i\|P_{\bm{1}^\perp}\mathrm{d}\bm{q}\|_2.
    \end{aligned}
    \end{equation}

    Plugging (\ref{proof:the4.2:eq7}) back into (\ref{proof:the4.2:eq4}), the proof completes.
\end{IEEEproof}

\begin{remark}\label{rem4.5}
\textit{
    The lower bound is non-trivial when
    \begin{equation}\label{eq4.15}
        \|\mathrm{d}\bm{q}\|_2<\frac{2\min_i\mathcal{S}_i(q(\bm{i}))}{L}\cdot\frac{\|P_{\bm{1}^\perp}\mathrm{d}\bm{q}\|_2}{\|\mathrm{d}\bm{q}\|_2},
    \end{equation}
    in which $\|P_{\bm{1}^\perp}\mathrm{d}\bm{q}\|_2/\|\mathrm{d}\bm{q}\|_2\in[0,1]$ is the effective perturbation: the ratio of $\mathrm{d}\bm{q}$ not absorbed by the shift-invariance.
}
\end{remark}

We first discuss the upper bound.
Theorem \ref{the4.2} provides a logits-level upper bound of the label transformation $\bm{v}_o$, which is different from existing logits-level studies, we give some examples here.
Let $n$ be the softmax dimension and $R$ be the input and query matrix radius bound (i.e., $\|\bm{i}\|_2,\|\bm{A}\|_2\leq R$), if small perturbation assumption is satisfied, then with $\beta$ the greatest lower bound of the softmax partition sums $\sum_j e^{q_j}$, upper bounds $n^{1.5}e^{10R^2}$ and $4\beta^{-2}n^{1.5}Re^{2R^2}$ are provided by \cite{li2024the} and \cite{gao2023in}, respectively.
Although the aforementioned results are also logits-level, they componentwise bound the exponentials and the partition function separately (numerator and denominator in (\ref{eq3.1})), which requires the radius bound and the small perturbation assumptions.
Besides, the exponential form scale is inherited from the \textit{token-level analysis} \cite{kim2021the,castin24how}.
Meanwhile, our proposed upper bound is dimension free, radius bound free and does not require the small perturbation assumption, the reason is that the context keys are folded into matrix $\bm{A}$ and the structure of the Jacobian is applied.

Then we comes to the lower bound.
To the best of our knowledge, the only lower bound discussion is provided by \cite{nikolaou2026language}, which gives a qualitative result: transformer language models mapping discrete input sequences to their corresponding sequence of continuous representations are injective, and proves it mathematically.
Our proposed lower bound complements the result over softmax regression based models and gives the constant $\min_i\mathcal{S}_i$ via the structure of Jacobian.

\subsection{Random Case}

In the random case, the input perturbation $\bm{\eta}$ and the logits perturbation $\mathrm{d}\bm{q}$ are random variables, e.g., $\bm{\eta}=\bm{\beta}+\bm{\beta_n}$ and $\mathrm{d}\bm{q}=\bm{b}$ in Algorithm \ref{alg4.1}.
As discussed in Section \ref{sec4}, we begin with the Gaussian and the Laplace conditions here.

It is easy to follow that by Taylor expansion, the label transformation can be decomposed by
\begin{equation}\label{eq4.16}
    \bm{v}_o=\bm{J}\mathrm{d}\bm{q}+\underbrace{\bm{\mathcal{T}}_2+\bm{\mathcal{T}}_3+\bm{\mathcal{T}}_4}_{\bm{r}},
\end{equation}
where $\bm{\mathcal{T}}_m$ denotes the $m$-th order term in the Taylor expansion, meanwhile, $\bm{\mathcal{T}}_4$ is the last term here, so it is the $4$-th order remainder.

\begin{theorem}\label{the4.3}
    Let $\mathrm{d}\bm{q}\sim\mathcal{N}\left(\bm{0},\bm{\Sigma}\right)$ be the Gaussian random noise and $\bm{\mu}=[\mu_1,\mu_2,\cdots,\mu_k]$ is the shift vector, then with $\|\bm{\Sigma}\|_2=\tau^2$, the label transformation has
    \begin{equation}\label{eq4.16.1}
        \mathbb{E}[\bm{v}_o]=\bm{\mu}+\mathbb{E}[\bm{\mathcal{T}}_4],\quad\mathrm{Cov}(\bm{v}_o)=\bm{J}\Sigma\bm{J}^\top+\bm{\mathcal{R}},
    \end{equation}
    with 
    \begin{equation}\label{eq4.16.2}
    \begin{aligned}
        \|\mathbb{E}[\bm{\mathcal{T}}_4]\|_2&\leq c\cdot\mathbb{E}[\|\mathrm{d}\bm{q}\|_2^4], \\
        \|\bm{\mathcal{R}}\|_2&\leq L\|\bm{J}\|_2\left(\mathbb{E}[\|\mathrm{d}\bm{q}\|_2^4]\right)^{3/4}+\frac{L^2}{4}\mathbb{E}[\|\mathrm{d}\bm{q}\|_2^4]
    \end{aligned}
    \end{equation}
    for some constant $c$, in which $\mu_i=\frac{1}{2}\mathrm{tr}\left(\bm{H}^i\bm{\Sigma}\right)$, $\bm{H}^i$ is the Hessian of the $i$-th softmax component, $\mathrm{tr}(\cdot)$ denotes the trace of a matrix. %$\bm{\mathcal{R}}=\mathbb{E}[\bm{J}\mathrm{d}\bm{q}\bm{r}^\top]+\mathbb{E}[\bm{r}\mathrm{d}\bm{q}^\top\bm{J}^\top]+\mathrm{Cov}(\bm{r})$.
    Besides, let $\nu_1$ be the distribution of $\bm{v}_o$, and denote $\nu_2=\mathcal{N}(\bm{\mu},\bm{J}\bm{\Sigma}\bm{J}^\top)$, then
    \begin{equation}\label{eq4.17}
        W_2(\nu_1,\nu_2)^2\leq\left(\frac{L^2}{4}+2c\cdot\|\bm{\mu}\|_2\right)\mathbb{E}[\|\mathrm{d}\bm{q}\|_2^4].
    \end{equation}
\end{theorem}

\begin{IEEEproof}
    By Taylor expansion, we have
    \begin{equation}\label{proof:the4.3:eq1}
        [\bm{v}_o]_i=[\bm{J}\mathrm{d}\bm{q}]_i+\frac{1}{2}\mathrm{d}\bm{q}^\top\bm{H}^i\mathrm{d}\bm{q}+\mathcal{T}_3^{(i)}(\mathrm{d}\bm{q})+\mathcal{T}_4^{(i)}(\mathrm{d}\bm{q}),
    \end{equation}
    where $[\cdot]_i$ denotes the $i$-th element of a vector, and $\mathcal{T}_m^{(i)}(\cdot)$ denotes the $m$-order term in the Taylor expansion of the $i$-th softmax component.
    Meanwhile, as described in Theorem \ref{the4.3}, $\mathcal{T}_4$ is the $4$-th order remainder.

    Thus, we have
    \begin{equation}\label{proof:the4.3:eq2}
    \begin{aligned}
        \mathbb{E}\left[[\bm{v}_o]_i\right]&=\frac{1}{2}\mathbb{E}\left[\mathrm{d}\bm{q}^\top\bm{H}^i\mathrm{d}\bm{q}\right]+\mathbb{E}\left[\mathcal{T}_4^{(i)}(\mathrm{d}\bm{q})\right], %\\
        % &=\frac{1}{2}\mathrm{tr}\left(\bm{H}^i\bm{\Sigma}\right)
    \end{aligned}
    \end{equation}
    because of the symmetry of Gaussian distribution, deriving
    \begin{equation}\label{proof:the4.3:eq3}
        \mathbb{E}\left[\left[\bm{J}\mathrm{d}\bm{q}\right]_i\right]=\mathbb{E}\left[\mathcal{T}_3^{(i)}(\mathrm{d}\bm{q})\right]=0.
    \end{equation}

    For the quadratic term, we have
    \begin{equation}\label{proof:the4.3:eq4}
        \frac{1}{2}\mathbb{E}\left[\mathrm{d}\bm{q}^\top\bm{H}^i\mathrm{d}\bm{q}\right]=\frac{1}{2}\mathrm{tr}\left(\bm{H}^i\bm{\Sigma}\right).
    \end{equation}

    For the forth-order remainder, for some constant $c_i$,
    \begin{equation}\label{proof:the4.3:eq5}
        \left|\mathbb{E}\left[\mathcal{T}_4^{(i)}(\mathrm{d}\bm{q})\right]\right|\leq c_i\cdot\mathbb{E}\left[\|\mathrm{d}\bm{q}\|_2^4\right].
    \end{equation}

    Plugging (\ref{proof:the4.3:eq4}), (\ref{proof:the4.3:eq5}) back into (\ref{proof:the4.3:eq2}), we have
    \begin{equation}\label{proof:the4.3:eq6}
        \mathbb{E}[\bm{v}_o]=\bm{\mu}+\mathbb{E}\left[\bm{\mathcal{T}_4}\right]
    \end{equation}
    with $\|\mathbb{E}[\bm{\mathcal{T}}_4]\|_2\leq c\cdot\mathbb{E}[\|\mathrm{d}\bm{q}\|_2^4]$ for some constant $c$, which completes the proof of the expectation.

    Again, by Taylor expansion $\bm{v}_o=\bm{J}\mathrm{d}\bm{q}+\bm{r}$, we have
    \begin{equation}\label{proof:the4.3:eq7}
    \begin{aligned}
        \mathrm{Cov}(\bm{v}_o)=\bm{J}\Sigma\bm{J}^\top+\underbrace{\mathbb{E}\left[\bm{J}\mathrm{d}\bm{q}\bm{r}^\top\right]+\mathbb{E}\left[\bm{r}\mathrm{d}\bm{q}^\top\bm{J}^\top\right]+\mathrm{Cov}(\bm{r})}_{\bm{\mathcal{R}}}.
    \end{aligned}
    \end{equation}

    Then with 
    \begin{equation}\label{proof:the4.3:eq8}
    \begin{aligned}
        \left\|\mathbb{E}\left[\bm{J}\mathrm{d}\bm{q}\bm{r}^\top\right]\right\|_2&\leq\mathbb{E}\left[\|\bm{J}\mathrm{d}\bm{q}\|_2\|\bm{r}\|_2\right] \\
        &\leq\|\bm{J}\|_2\mathbb{E}\left[\|\mathrm{d}\bm{q}\|_2\|\bm{r}\|_2\right] \\
        &\leq\frac{L}{2}\|\bm{J}\|_2\mathbb{E}\left[\|\mathrm{d}\bm{q}\|_2^3\right] \\
        &\leq\frac{L}{2}\|\bm{J}\|_2\left(\mathbb{E}\left[\|\mathrm{d}\bm{q}\|_2^4\right]\right)^{3/4}
    \end{aligned}
    \end{equation}
    where the third inequality comes from (\ref{proof:the4.2:eq3}), and the last inequality holds because of the Jensen inequality.

    Due to the symmetry, term $\mathbb{E}\left[\bm{r}\mathrm{d}\bm{q}^\top\bm{J}^\top\right]$ also follows (\ref{proof:the4.3:eq8}).
    
    Besides, by the Cauchy–Schwarz inequality, $\|\mathrm{Cov}(\bm{r})\|_2\leq\mathbb{E}[\|\bm{r}\|_2^2]\leq L^2\cdot\mathbb{E}[\|\mathrm{d}\bm{q}\|_2^4]/4$, combining these terms together, the proof of covariance completes.

    For the Wasserstein distance, we first construct $\bm{Y}=\bm{J}\mathrm{d}\bm{q}+\bm{\mu}$, which satisfies $\bm{Y}\sim\mathcal{N}(\bm{\mu,\bm{J}\bm{\Sigma}\bm{J}^\top})=\nu_2$, then we have
    \begin{equation}\label{proof:the4.3:eq9}
        W_2(\nu_1,\nu_2)\leq\left(\mathbb{E}\left[\|\bm{v}_o-Y\|_2^2\right]\right)^{1/2}=\left(\mathbb{E}\left[\|\bm{r}-\bm{\mu}\|_2^2\right]\right)^{1/2},
    \end{equation}
    in which the first inequality holds because of the definition of $W_2$ distance and the last equation holds since $\bm{v}_o=\bm{J}\mathrm{d}\bm{q}+\bm{r}$, which also derives
    \begin{equation}\label{proof:the4.3:eq10}
        \mathbb{E}[\bm{r}]=\mathbb{E}[\bm{v}_o]-\mathbb{E}[\bm{J}\mathrm{d}\bm{q}]=\bm{\mu}+\mathbb{E}[\bm{\mathcal{T}_4}],
    \end{equation}
    since $\mathbb{E}[\bm{J}\mathrm{d}\bm{q}]=0$.

    Plugging (\ref{proof:the4.3:eq10}) back into (\ref{proof:the4.3:eq9}), we have
    \begin{equation}\label{proof:the4.3:eq11}
    \begin{aligned}
        \mathbb{E}\left[\|\bm{r}-\bm{\mu}\|_2^2\right]&=\mathbb{E}[\|\bm{r}\|_2^2]+\|\bm{\mu}\|_2^2-2\cdot\langle\mathbb{E}[\bm{r}],\bm{\mu}\rangle \\
        &=\mathbb{E}[\|\bm{r}\|_2^2]-\|\bm{\mu}\|_2^2-2\langle\mathbb{E}[\bm{\mathcal{T}_4}],\bm{\mu}\rangle\\
        &\leq\mathbb{E}[\|\bm{r}\|_2^2]+2\left\|\mathbb{E}[\bm{\mathcal{T}_4}]\right\|_2\|\bm{\mu}\|_2 \\
        &\leq\frac{L^2}{4}\mathbb{E}[\|\mathrm{d}\bm{q}\|_2^4]+2c\cdot\|\bm{\mu}\|_2\mathbb{E}[\|\mathrm{d}\bm{q}\|_2^4]
    \end{aligned}
    \end{equation}
    with the same constant $c$ given in (\ref{proof:the4.3:eq6}).
    
    Taking (\ref{proof:the4.3:eq11}) back into (\ref{proof:the4.3:eq9}), the proof completes.
\end{IEEEproof}

In Theorem \ref{the4.3}, most of high order terms are transformed to $\mathbb{E}[\|\mathrm{d}\bm{q}\|_2^4]$ (e.g., cubic term in (\ref{proof:the4.3:eq8})) since $\mathbb{E}[\|\mathrm{d}\bm{q}\|_2^4]=\mathrm{tr}(\bm{\Sigma})^2+2\mathrm{tr}(\bm{\Sigma}^2)$ \cite{petersen2012the}.
To guarantee DP, isotropic Gaussian with $\bm{\Sigma}=\tau^2\bm{I}$ is commonly applied, in this case, the results given in Theorem \ref{the4.3} reduce to $\bm{\mu}=\tau^2\bm{\mathcal{S}}\odot\left(\|\bm{\mathcal{S}}\|_2^2-\bm{\mathcal{S}}\right)$, where $\odot$ denotes the Hadamard (element-wise) product, $\bm{J}\bm{\Sigma}\bm{J}^\top=\tau^2\bm{J}^2$, and
\begin{equation}\label{eq4.18}
    W_2(\nu_1,\nu_2)^2\leq\left(\frac{L^2}{4}+2c\|\bm{\mu}\|_2\right)k(k+2)\tau^4,
\end{equation}
in which $k(k+2)\tau^4$ also comes from $\mathbb{E}[\|\mathrm{d}\bm{q}\|_2^4]=\mathrm{tr}(\bm{\Sigma})^2+2\mathrm{tr}(\bm{\Sigma}^2)$.

\begin{remark}\label{rem4.6}
\textit{
   For sufficiently small $\tau$, Theorem \ref{the4.3} comes to:
    \begin{equation}\label{eq4.19}
    \begin{aligned}
        \mathbb{E}[\bm{v}_o]=\bm{\mu}+\mathcal{O}(\tau^4)&,\quad\mathrm{Cov}(\bm{v}_o)=\bm{J}\bm{\Sigma}\bm{J}^\top+\mathcal{O}(\tau^4), \\
        W_2(\nu_1,\nu_2)&\leq\frac{L}{2}\sqrt{k(k+2)}\tau^2+\mathcal{O}(\tau^4).
    \end{aligned}
    \end{equation}
}
\end{remark}

\begin{corollary}\label{cor4.1}
    Let each dimension of $\mathrm{d}\bm{q}$ be sampled independently from $\mathrm{Lap}(\lambda)$ and $\bm{\mu}=2\lambda^2\bm{\mathcal{S}}\odot(\|\bm{\mathcal{S}}\|_2^2-\bm{\mathcal{S}})$, the label transformation has
    \begin{equation}\label{eq4.20}
        \mathbb{E}[\bm{v}_o]=\bm{\mu}+\mathbb{E}[\bm{\mathcal{T}}_4],\quad\mathrm{Cov}(\bm{v}_o)=2\lambda^2\bm{J}^2+\bm{\mathcal{R}},
    \end{equation}
    with the same $\|\mathbb{E}[\bm{\mathcal{T}}_4]\|_2,\|\bm{\mathcal{R}}\|_2$ bounds given in Theorem \ref{the4.3}.
    Besides, denote the distributions of $\bm{v}_o$ and $\bm{J}\mathrm{d}\bm{q}+\bm{\mu}$ by $\nu_1$ and $\nu_2$, respectively, then 
    By replacing $\bm{\mu}$, $W_2(\nu_1,\nu_2)$ also enjoys the same guarantee as given in Theorem \ref{the4.3}.
\end{corollary}

\begin{IEEEproof}
    Since the applied Laplace random noise is also zero-mean and symmetric, and Taylor expansion over $\bm{v}_o$ is the same, the proof is similar to Theorem \ref{the4.3}, with difference over $\bm{\Sigma}$.

    With each element independently drawn from $\mathrm{Lap}(\lambda)$, we have the covariance matrix $\bm{\Sigma}=2\lambda^2\bm{I}$, and the $i$-th element of $\bm{\mu}$ satisfies
    \begin{equation}\label{proof:cor4.1:eq1}
        \mu_i=\frac{1}{2}\mathrm{tr}\left(\bm{H}^i\bm{\Sigma}\right)=\lambda^2\mathrm{tr}\left(\bm{H}^i\right)=2\lambda^2\mathcal{S}_k(\|\bm{\mathcal{S}}\|_2^2-\mathcal{S}_k),
    \end{equation}
    which derives $\bm{\mu}$ by taking the matrix form.

    Besides, for the covariance, given $\bm{\Sigma}=2\lambda^2\bm{I}$, we have
    \begin{equation}\label{proof:cor4.1:eq2}
        \bm{J}\bm{\Sigma}\bm{J}^\top=2\lambda^2\bm{J}^2,
    \end{equation}
    which completes the proof.
\end{IEEEproof}

\begin{remark}\label{rem4.7}
\textit{
For Laplace distribution, the $4$-th term satisfies \cite{kotz2001the}
\begin{equation}\label{eq4.21}
    \mathbb{E}[\|\mathrm{d}\bm{q}\|_2^4]=4k(k+5)\lambda^4.
\end{equation}
Meanwhile, with $\lambda$ sufficiently small, the results become
\begin{equation}\label{eq4.22}
    \begin{aligned}
        \mathbb{E}[\bm{v}_o]=\bm{\mu}+\mathcal{O}(\lambda^4)&,\quad\mathrm{Cov}(\bm{v}_o)=2\lambda^2\bm{J}^2+\mathcal{O}(\lambda^4), \\
        W_2(\nu_1,\nu_2)&\leq L\sqrt{k(k+5)}\lambda^2+\mathcal{O}(\lambda^4),
    \end{aligned}
    \end{equation}
similar to Remark \ref{rem4.6}.
}
\end{remark}

We then extend the random noise to settings beyond Gaussian or Laplace distributions, and give the expected label transformation.

\begin{theorem}\label{the4.5}
    For isotropic random $\mathrm{d}\bm{q}$ with zero-mean and covariance $\mathrm{Cov}(\mathrm{d}\bm{q})=\tau^2\bm{I}$, if $\mathbb{E}[\|\mathrm{d}\bm{q}\|_2^4]<\infty$, the label transformation satisfies
    \begin{equation}\label{eq4.23}
        \mathbb{E}\left[\|\bm{v}_o\|_2^2\right]=\tau^2\mathrm{tr}(\bm{J}^2)+\mathcal{O}(\tau^3)+\mathcal{O}(\tau^4).
    \end{equation}
\end{theorem}

\begin{IEEEproof}
    Via (\ref{eq4.16}), we have
    \begin{equation}\label{proof:the4.5:eq1}
        \mathbb{E}\left[\|\bm{v}_o\|_2^2\right]=\mathbb{E}\left[\|\bm{J}\mathrm{d}\bm{q}\|_2^2\right]+2\mathbb{E}\langle\bm{J}\mathrm{d}\bm{q},\bm{r}\rangle+\mathbb{E}\left[\|\bm{r}\|_2^2\right],
    \end{equation}
    in which the first term on the right hand side of the equation
     \begin{equation}\label{proof:the4.5:eq2}
        \mathbb{E}\left[\|\bm{J}\mathrm{d}\bm{q}\|_2^2\right]=\mathrm{tr}\left(\bm{J}\mathrm{Cov}(\mathrm{d}\bm{q})\bm{J}^\top\right)=\tau^2\mathrm{tr}(\bm{J}^2).
    \end{equation}

    Meanwhile, with (\ref{proof:the4.2:eq3}) and (\ref{proof:the4.3:eq8}), the second and the last terms on the right hand side of (\ref{proof:the4.5:eq1}) satisfy are of the order $\mathcal{O}(\tau^3)$ and $\mathcal{O}(\tau^4)$, respectively, which completes the proof.
\end{IEEEproof}

For $\tau$ sufficiently small, terms $\mathcal{O}(\tau^3)$ and $\mathcal{O}(\tau^4)$ can be omitted.
Meanwhile, if $\mathrm{d}\bm{q}$ is sampled from a symmetric (about $0$) distribution (e.g., in Algorithm \ref{alg4.1}), term $\mathcal{O}(\tau^3)$ vanishes.
Besides, it is easy to follow that $\mathrm{tr}(\bm{J}^2)\in(0,1/4]$.

The randomness discussed in this section contributes to the robustness and the privacy.
For robustness, the random ICL output is a smoothed classifier from the perspective of \cite{cohen2019certified}, the weighted vote under input random noise carries a certified $\ell_2$ radius, and provides a robustness-DP connection \cite{lecuyer2019certified}.
For privacy, the random noise flattens the distribution of the original softmax output, thus improves the model-internal aggregation discussed in \ref{sec4.2}.
Additionally, a single-layer attention step over a context is equivalent to a gradient-descent step of linear regression on the context \cite{von2023transformers}, as a result, the random ICL is equivalent to DP-SGD with proper designed random noise, and we leave the connections between DP-SGD,  random ICL, and PQDP to future work.

\subsection{Demonstration Label DP via MDIP}\label{sec4.2}

In the ICL regime, the demonstration label privacy is concerned \cite{zheng2024locally}, we show that our proposed MDIP method can guarantee the demonstration label DP and further discover the \textit{model-internal privacy budget amortization} property.

We consider the ICL setting that demonstration texts and labels are fed into the model, in which demonstration texts are public, demonstration labels are sensitive, and the attention weights do not depend on labels \cite{zheng2024locally,chen2024training,von2023transformers}.
Let $m$ demonstrations carry one-hot labels $\bm{y_1},\bm{y_2},\cdots,\bm{y_m}$, with the attention weight $\bm{w}=[w_1,w_2,\cdots,w_m]$, then ICL predictions can be formulated by the attention vote
\begin{equation}\label{eq4.5}
    \bm{v}=\sum_{j}w_j\cdot\bm{y_j}.
\end{equation}
Adjacent demonstration label sets and corresponding DP definitions are defined similar to Section \ref{sec3}, it is easy to follow that $\Delta_1=2$ and $\Delta_2=\sqrt{2}$ for the demonstration label.

By applying output perturbation, if perturbed $\bm{v_b}=\bm{v}+\bm{b}$ with random noise $\bm{b}$ the same distribution as given in Lemma \ref{lem4.1}, the demonstration label DP can be guaranteed.
Furthermore, via MDIP, the aforementioned output perturbation can be transformed to input (label) perturbation, for the $j$-th label,
\begin{equation}\label{eq4.6}
    \bm{y_p^{(j)}}=\bm{y_j}+\frac{w_j}{\|\bm{w}\|_2^2}\bm{b}.
\end{equation}
The proof is similar to Theorem \ref{the4.1}\footnote{In this section, our main focus is on the amortization effect over the demonstration label DP budget, which is independent to the transmitted vector, so we do not elaborate on random noise injected into the null space in detail. The privacy of the transmitted vector can be extended by the same decomposition given in Section \ref{sec4}.}.

\begin{table*}[t]
  \centering
  \begin{threeparttable}
  \caption{Maximum and average $\|\mathcal{S}(q(\bm{i_p}))-\mathcal{S}(q(\bm{i})+\bm{b})\|_2$ under different conditions\tnote{1}}
  \label{tab1}
  \begin{tabular}{c c c c c c c c c}
  \toprule
  & full rank & non-full rank& $\kappa=10^0$ & $\kappa=10^2$ & $\kappa=10^4$ & $\kappa=10^6$ & $\kappa=10^8$ & $\kappa=10^{10}$ \\
  \midrule
  Gaussian MAX & $1.8\times10^{-15}$ & $1.5\times10^{-15}$ & $8.5\times10^{-16}$ & $3.7\times10^{-15}$ & $6.5\times10^{-13}$ & $4.1\times10^{-11}$ & $3.3\times10^{-9}$ & $6.1\times10^{-7}$ \\
  Gaussian AVG & $2.9\times10^{-16}$ & $1.7\times10^{-16}$ & $1.4\times10^{-16}$ & $3.7\times10^{-16}$ & $4.5\times10^{-14}$ & $2.1\times10^{-12}$ & $2.4\times10^{-10}$ & $4.7\times10^{-8}$ \\
  Laplace MAX & $3.6\times10^{-14}$ & $5.7\times10^{-14}$ & $8.9\times10^{-15}$ & $2.1\times10^{-14}$ & $2.4\times10^{-12}$ & $1.7\times10^{-10}$ & $1.1\times10^{-8}$ & $2.3\times10^{-6}$ \\
  Laplace AVG & $3.3\times10^{-15}$ & $3.9\times10^{-15}$ & $7.1\times10^{-16}$ & $8.2\times10^{-16}$ & $8.9\times10^{-14}$ & $4.8\times10^{-12}$ & $4.3\times10^{-10}$ & $9.3\times10^{-8}$ \\
  \bottomrule
  \end{tabular}
  \begin{tablenotes}[flushleft]
  \footnotesize
  \item[1] For the non-full rank condition, the gap comes to $\|\mathcal{S}(q(\bm{i_p}))-\mathcal{S}(q(\bm{i})+\bm{A}\bm{A}^{+}\bm{b})\|_2$.
  \end{tablenotes}
  \end{threeparttable}
\end{table*}

\begin{figure*}[!t]
\centering
\subfloat[$\delta>0$]{\includegraphics[width=0.45\linewidth]{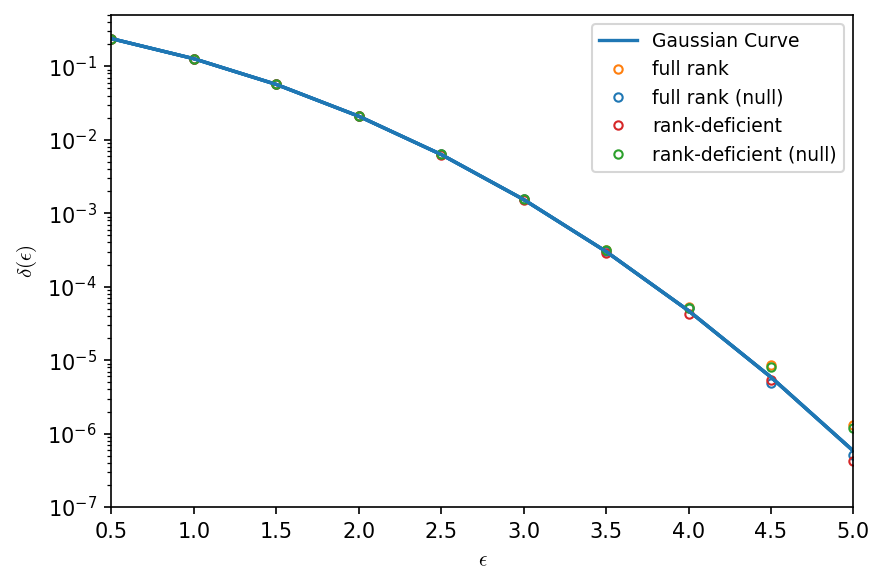}\label{fig1a}}
\hfil
\subfloat[$\delta=0$]{\includegraphics[width=0.45\linewidth]{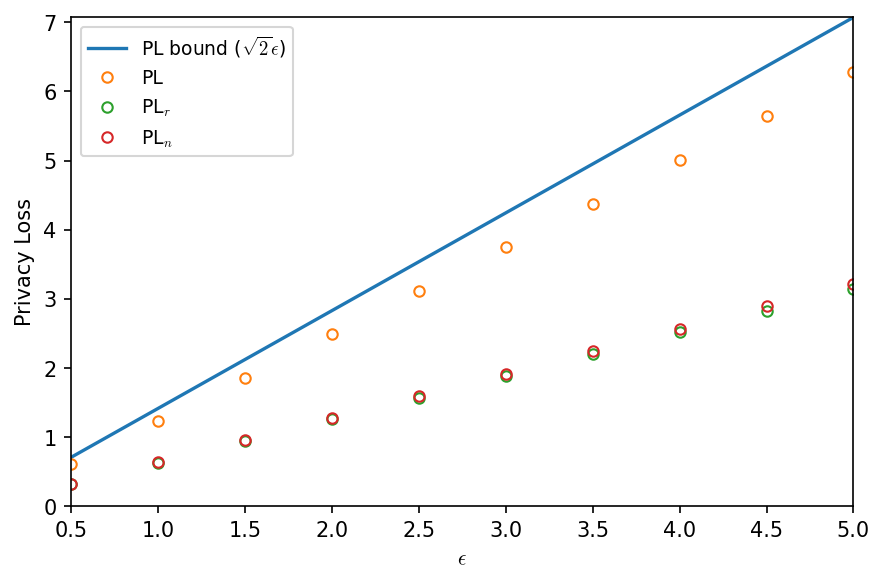}\label{fig1b}}
\caption{Privacy guarantee of the transmitted vector.}
\label{fig1}
\end{figure*}

\subsubsection*{Privacy Budget Amortization}

Since the weighted aggregate release is with form given in (\ref{eq4.5}), the model flattens the sensitivity via weights $w_j$, so we allocate the \textit{weighted privacy budget}, rather than allocate the same (overall) privacy budget to all members (demonstrations).
In this way, opposite to the model-external aggregation method such as sample-and-aggregate \cite{wu2024privacy}, we propose an amortization method depending on model and data, called \textit{model-internal aggregation}.

We first consider $\delta=0$, each member has $\epsilon_j=2w_j/\lambda$, and the overall guarantee is $\max_j\epsilon_j$.
Note that $\epsilon=2/\lambda$ is the unweighted budget, under uniform attention case $\max_j\epsilon_j=2/(m\lambda)$ since $w_j=1/m$, a $1/m$ dilution can be achieved in the best case.

Then, for $\delta>0$, we drop the lower tail for simplicity and consider the curve
\begin{equation}\label{eq4.7}
    \delta=\Phi\big(\frac{\Delta_2}{2\sigma}-\frac{\varepsilon\sigma}{\Delta_2}\big),
\end{equation}
which would not affect the promised privacy and can be equivalently written as
\begin{equation}\label{eq4.8}
    \epsilon_j=\frac{(w_j\Delta_g)^2}{2\sigma^2}+\frac{w_j\Delta_g}{\sigma}\Phi^{-1}(1-\delta)
\end{equation}
for each member, deriving
\begin{equation}\label{eq4.9}
     \max_j\epsilon_j=\frac{\Delta_g^2}{2\sigma^2}\|\bm{w}\|_\infty^2+\frac{\Delta_g\|\bm{w}\|_\infty}{\sigma}\Phi^{-1}(1-\delta),
\end{equation}
which respectively yields $1/m$ and $1/m^2$ improvements in linear and quadratic terms under the best uniform attention case, relative to the unweighted curve.

\begin{remark}\label{rem4.4}
\textit{
    From the view of R{\'e}nyi Differential Privacy (RDP) \cite{mironov2017renyi}, the approximation in (\ref{eq4.7}) can be removed. 
    RDP gives privacy budget $\epsilon_j(\alpha)=\alpha\cdot(w_j\Delta_g)^2/(2\sigma^2)$ with the same $\sigma$ as in Lemma \ref{lem4.1} to each member, which satisfies
    \begin{equation}\label{eq4.11}
         \max_{j}\epsilon_j(\alpha)=\frac{\alpha\Delta_{g}^{2}}{2\sigma^2}\|\bm{w}\|_\infty^2,
    \end{equation}
    which yields a $1/m^2$ improvement under the uniform case.
}
\end{remark}

\begin{example}\label{exp4.1}
\textit{
    In (\ref{eq4.5}), the model is supposed to be the weighted form, here we give some examples.
    (a) Linear or kernel attention ICL: $\bm{y_j}$ is the $j$-th demonstration label, $w_j$ is the attention weight;
    (b) Multi-head ICL: $\bm{y_j}$ is the $j$-th demonstration label, $w_j$ is the voting weight averaged over heads;
    (c) Retrieval-augmented inference: For the $j$-th retrieved document, $\bm{y_j}$ is the label, $w_j$ is the retrieval weight;
    (d) Ensemble of demonstration sets: $\bm{y_j}$ is the prediction of the $j$-th demonstration set, $w_j$ is the learned combination weight.
    Besides, the weighted form is commonly used in the settings such as ensemble learning, Mixture-of-Experts (MoE), etc.
    Our proposed model-internal privacy budget amortization method can be further generalized to these settings.
}
\end{example}

\begin{figure*}[!t]
\centering
\subfloat[Upper bound]{\includegraphics[width=0.45\linewidth]{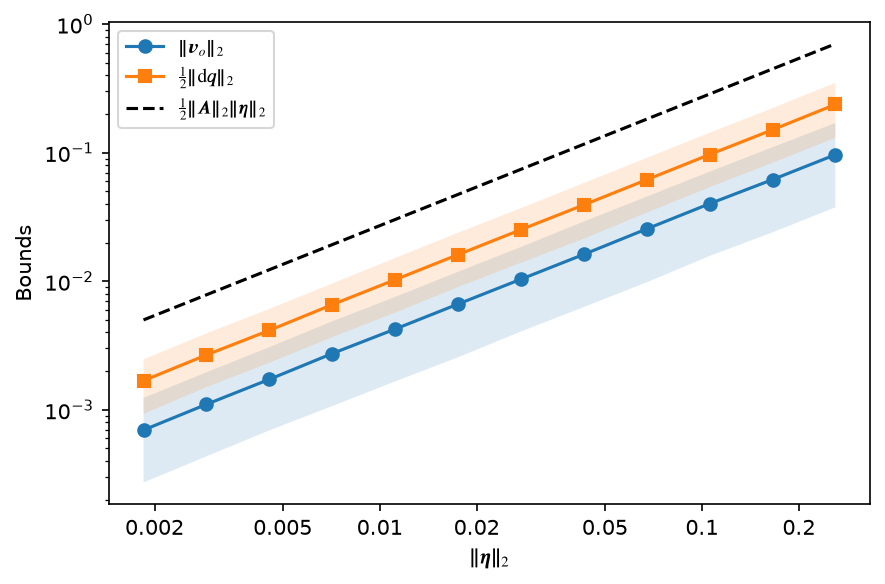}\label{fig2a}}
\hfil
\subfloat[Lower bound]{\includegraphics[width=0.45\linewidth]{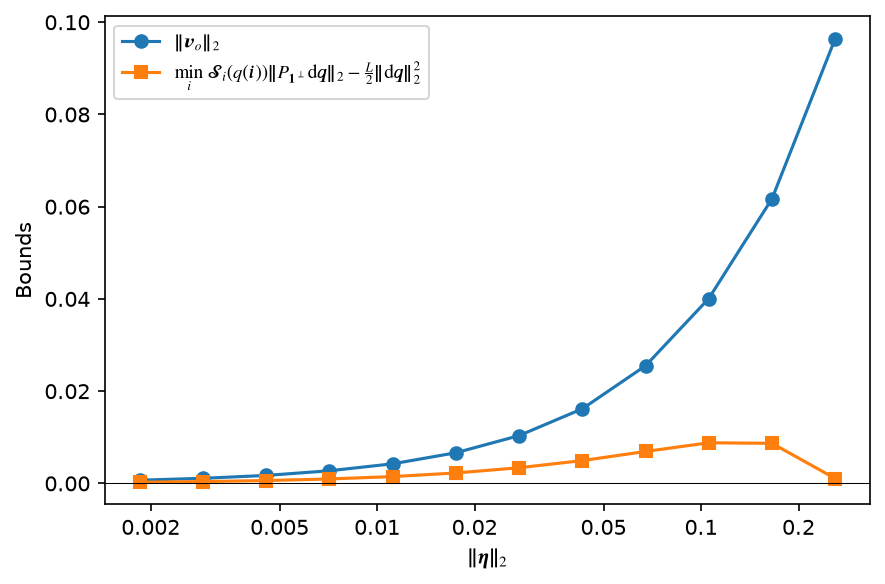}\label{fig2b}}
\caption{Upper and lower bounds of deterministic ICL.}
\label{fig2}
\end{figure*}

\begin{figure*}[!t]
\centering
\subfloat[Gaussian]{\includegraphics[width=0.45\linewidth]{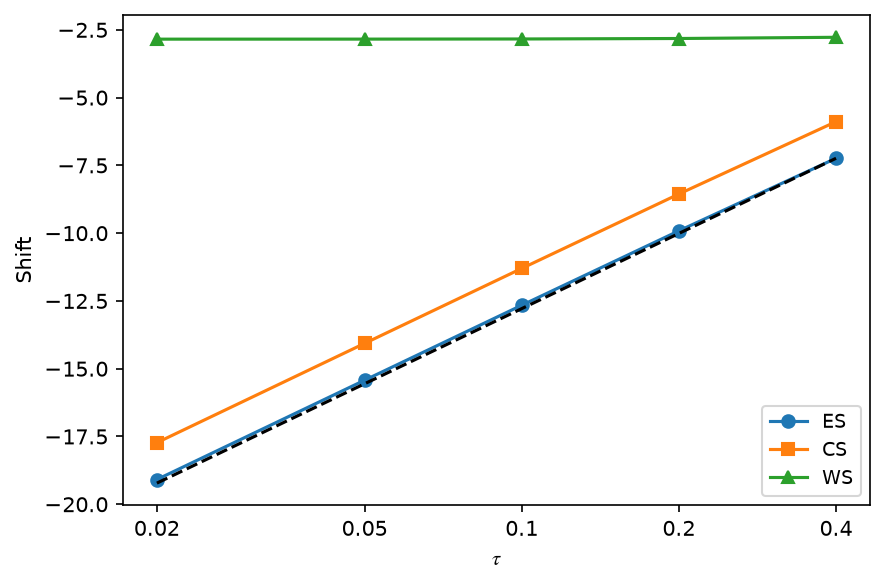}\label{fig3a}}
\hfil
\subfloat[Laplace]{\includegraphics[width=0.45\linewidth]{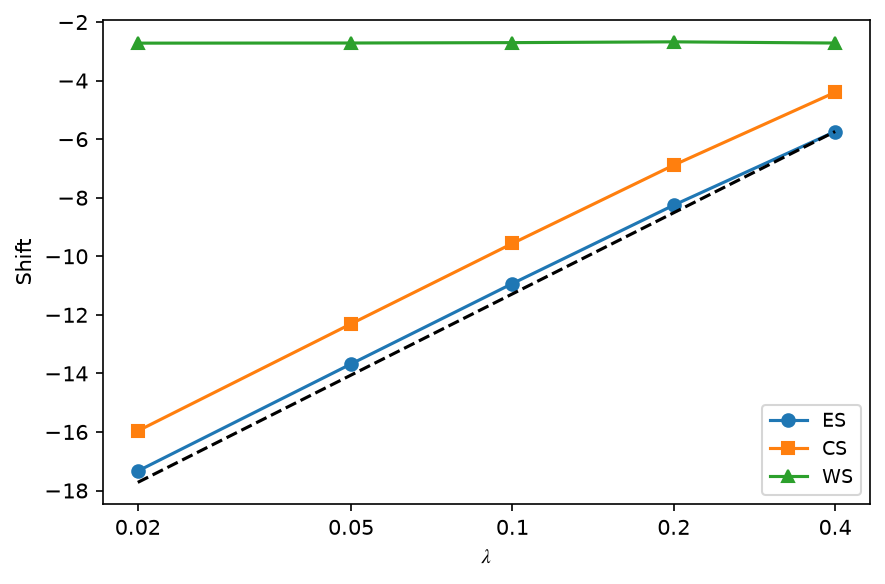}\label{fig3b}}
\caption{Distribution of $\bm{v}_o$ over Gaussian and Laplace $\mathrm{d}\bm{q}$.}
\label{fig3}
\end{figure*}

\section{Experiments}\label{sec5}

\subsection{Numerical Experiments}

We first evaluate the equivalence between input and output perturbation methods.

In this case, we set $\Delta_{\bm{i}}=2.0$ and an input $\bm{i}$ is randomly sampled and fixed.
For the full rank condition, the matrix $\bm{A}\in\mathbb{R}^{4\times20}$ with standard Gaussian entries is randomly generated, and $\bm{A}=\bm{U}\mathrm{diag}(s_1,s_2,s_3,0)\bm{V}^\top$ with $\mathrm{rank}(\bm{A})=3$ is constructed for the non-full rank condition by applying SVD.
Besides, to evaluate the results over ill-conditioned matrices, we design $\bm{A}_{\kappa}$ share the same direction with $\bm{A}$, with different condition numbers $\kappa\in\{1,10^2,10^4,10^6,10^8,10^{10}\}$.
Meanwhile, we sample $10^6$ Laplace and Gaussian random noise $\bm{b}$ and compute corresponding $\bm{\beta},\bm{\beta_n}$ for each conditions, the maximum (MAX) and average (AVG) values of $\|\mathcal{S}(q(\bm{i_p}))-\mathcal{S}(q(\bm{i})+\bm{b})\|_2$ are given in Table \ref{tab1}.

The results given in Table \ref{tab1} shows that our proposed MDIP is equivalent to the output perturbation, independent of the noise type, the gap is less than $10^{-6}$ under most conditions, for well-conditioned matrix $\bm{A}$, the gap is approximately of the order $10^{-16}$, which can be omitted.

Then we evaluate the privacy guarantee of the transmitted vector $\bm{i_p}$. 
For $\delta>0$, we set $\epsilon\in(0.0,5.0]$, $\sigma=\|\bm{A}\|_2\Delta_{\bm{i}}$, the results are shown in Figure \ref{fig1}, in which the blue curve is the analytic Gaussian curve given in Lemma \ref{lem4.1}, and circle markers are empirical $\epsilon,\delta(\epsilon)$ couples.
For $\delta=0$, since it is a pointwise guarantee, so we apply the privacy loss ($\mathrm{PL}$) over the same $\epsilon$, defined as
\begin{equation}\label{sec5:eq1}
    \mathrm{PL}(\bm{i_p})=\ln\frac{p_{\bm{i}}(\bm{i_p})}{p_{\bm{i'}}(\bm{i_p})}=\mathrm{PL}_r+\mathrm{PL}_n,
\end{equation}
to demonstrate the privacy property of the transmitted vector, in which $\mathrm{PL}_r,\mathrm{PL}_n$ denote the privacy loss over the row space and null space, respectively.
Meanwhile, we make SVD of $\bm{A}$ and construct adjacent $\bm{i}\sim\bm{i'}$ by the worst case: 1) Get the top right singular direction $\bm{u}_r$, a null space basis direction $\bm{u}_n$ and their combination $\bm{u}_c=(\bm{u}_r+\bm{u}_n)/\sqrt{2}$; 2) Scale each by  $\bm{v}_r=\Delta_{\bm{i}}\bm{u}_r,\bm{v}_n=\Delta_{\bm{i}}\bm{u}_n,\bm{v}_c=\Delta_{\bm{i}}\bm{u}_c$; 3) Design $3$ adjacent inputs $\bm{i'}=\bm{i}-\bm{v}$, where $\bm{v}\in\{\bm{v}_r,\bm{v}_n,\bm{v}_c\}$.

As shown in Figure \ref{fig1}, the empirical $\epsilon,\delta(\epsilon)$ couples fit the analytic Gaussian curve (Figure \ref{fig1a}), and the privacy losses under different budgets are strictly below the bound line (Figure \ref{fig1b}), which demonstrate the transmitted vector enjoys the same DP with the release, as discussed in Remark \ref{rem4.1}.
In this way, the randomized mechanism is performed locally by the data holder ($d_{\mathcal{X}}$ privacy is guaranteed), and a trusted server is not required.

Now we come to the ICL setting.
The upper and lower bounds given in Theorem \ref{the4.2} (the deterministic case) is evaluated in Figure \ref{fig2}, in which the input perturbation $\|\bm{\eta}\|_2$ is set from $0.001$ to $1.0$, each sampled $10^4$ times for average.
For the upper bound, Figure \ref{fig2} (a) shows that from top to bottom, the lines are black, orange, and blue, following Theorem \ref{the4.2} (a), in which the orange and the blue shadows represent the 10\%–90\% quantile band.
For the lower bound, Figure \ref{fig2} (b) validates Theorem \ref{the4.2} (b), with the increasing of $\|\bm{\eta}\|_2$, the orange line first increases and then decreases, since it is of linear and quadratic forms under small and large $\|\bm{\eta}\|_2$, respectively.
Besides, it is worth noting that the lower bound becomes trivial under large $\|\bm{\eta}\|_2$ settings, which is also in line with Theorem \ref{the4.2} (b), as discussed in Remark \ref{rem4.5}.

For the random case, we first show the distribution of $\bm{v}_o$ when $\mathrm{d}\bm{q}$ is Gaussian and Laplace, as shown in Figure \ref{fig3}.
We draw $2\times10^5$ $\mathrm{d}\bm{q}$ under corresponding distribution at each $\tau,\lambda\in\{0.02,0.05,0.1,0.2,0.4\}$ and show the expectation, the covariance, and the $W_2$ distance.
We denote the expectation shift (ES), the covariance shift (CS), and the $W_2$ distance shift (WS) by $\log\|\mathbb{E}[\bm{v}_o]-\bm{\mu}\|_2$, $\log\|\mathrm{Cov}(\bm{v}_o)-\bm{J}\bm{\Sigma}\bm{J}^\top\|_2$, and $\log(W_2^2)-\log((\frac{L^2}{4}+2c\|\bm{\mu}\|_2)\mathbb{E}[\|\mathrm{d}\bm{q}\|_2^4])$, respectively.

In Figure \ref{fig3}, since $\log(\cdot)$ is applied over ES, CS, and WS (the vertical coordinate), the real gap between $\mathbb{E}[\bm{v}_o]$ and $\bm{\mu}$ is of the order $10^{-9}$ to $10^{-3}$ (slight fluctuations exist over Gaussian and Laplace conditions), for $\mathrm{Cov}(\bm{v}_o)$ and $\bm{J}\bm{\Sigma}\bm{J}^\top$, the gap comes to the order $10^{-8}$ to $10^{-2}$.
With the increasing of $\tau$ and $\lambda$, ES and CS increase, since $\|\mathrm{d}\bm{q}\|_2$ becomes larger, meanwhile, they (the orange and the blue lines) follow the same trend as the black line, which is a baseline whose slope is $4$, demonstrating the theoretical results given in Theorem \ref{the4.3} and Corollary \ref{cor4.1}.
For the $W_2$ distance, it is easy to follow that $(\frac{L^2}{4}+2c\|\bm{\mu}\|_2)\mathbb{E}[\|\mathrm{d}\bm{q}\|_2^4]$ strictly upper bounds $W_2^2$ since the green line falls into the negative range, however, the rate $W_2^2/((\frac{L^2}{4}+2c\|\bm{\mu}\|_2)\mathbb{E}[\|\mathrm{d}\bm{q}\|_2^4])$ is approximately 0.06 to 0.07, which means that the upper bound is relatively loose, a tighter $W_2$ upper bound is left for future work.

\begin{figure}[!t]
\centering
\includegraphics[width=\linewidth]{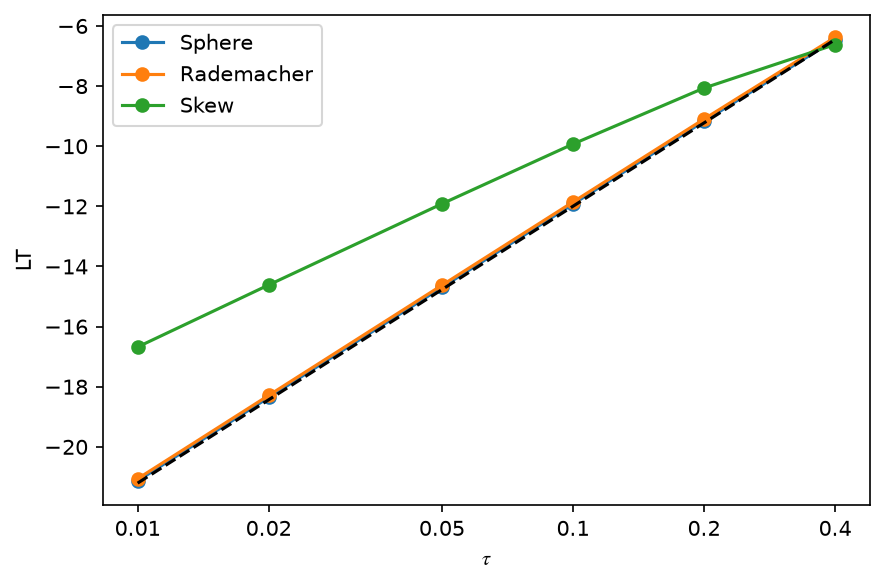}
\caption{Label transformation for isotropic $\mathrm{d}\bm{q}$.}
\label{fig4}
\end{figure}

Furthermore, we consider general isotropic $\mathrm{d}\bm{q}$ with the same covariance given in Theorem \ref{the4.5}, we take sphere-uniform $\mathrm{d}\bm{q}=2\tau\bm{u}$ with $\bm{u}$ uniform on the unit sphere; Rademacher random noise, each coordinate independently drawn $\pm\tau$ with probability $0.5$; skewed two-point random noise, each coordinate drawn $\sqrt{3}\tau$ with probability $1/4$ and $-\tau/\sqrt{3}$ with probability $3/4$ as examples.
The label transformation (LT) $\log|\mathbb{E}\left[\|\bm{v}_o\|_2^2\right]-\tau^2\mathrm{tr}(\bm{J}^2)|$ is shown in Figure \ref{fig4}, in which the black line is with slope $4$, the same as in Figure \ref{fig3}.
Experimental results show that LT follows the theoretical result given in Theorem \ref{the4.5}, the gap is of the order $10^{-9}$ to $10^{-3}$, increasing with $\tau$.
Meanwhile, LT over the sphere-uniform and the Rademacher $\mathrm{d}\bm{q}$ follow the same trend as the black line, since these two distributions are symmetric and term $\mathcal{O}(\tau^3)$ vanishes, while LT of the skewed two-point $\mathrm{d}\bm{q}$ deviates from the black line since it is asymmetric and $\mathcal{O}(\tau^3)$ term dominates.

\subsection{Real Dataset Experiments}

The experiment is performed over datasets SST-2 \cite{socher2013recursive}, AG News \cite{zhang2015Character}, TREC \cite{li2002learning}, and DBPedia \cite{auer2007dbpedia}, and texts are mapped to a $384$-dimension embedding by the sentence encoder all-MiniLM-L6-v2 \cite{wang2020minilm}, which is publicly available and frozen during the experiment, without privacy issues.
Then we train single-layer attention classifiers with number of heads $h=1,2,4,8$, the trained classifiers are frozen in the experiment.

We consider existing perturbation methods DP-Forward \cite{du2023dp}, DPNR \cite{lyu2020differentially}, and ScoreShield \cite{razeghi2026scoreshield}, in which DPNR applies the Laplace mechanism and the other two apply the Gaussian mechanism, $\epsilon$ is set from $1.0$ to $15.0$ (similar to \cite{du2023dp,wu2024privacy,razeghi2026scoreshield}), and $\delta$ is set $10^{-4}$.
Logits differences (LD) and accuracy differences (AD) between input and output perturbations over real datasets are listed in Table \ref{tab2}.

One may observe that the LD is large, the reason is that for input and output perturbations, random noise is independently drawn, the noise sampling difference dominates LD, which is different from \ref{tab1}.
As a result, larger random noise (smaller $\epsilon$) flattens the logits, LD decreases with larger $\epsilon$.
When it comes to AD, the differences are of orders $10^{-2}$ or less, which means that input and output perturbations are equivalent within Monte-Carlo error.

\begin{table}[!t]
    \centering
    \caption{$\|\bm{w}\|_{\infty}$ over different datasets.}
    \label{tab3}
    \begin{tabular}{ccccc}
    \toprule
     & $h=1$ & $h=2$ & $h=4$ & $h=8$ \\
    \midrule
    SST-2 & 0.279 & 0.307 & 0.294 & 0.270 \\
    AG News & 0.394 & 0.436 & 0.437 & 0.412 \\
    TREC & 0.498 & 0.440 & 0.353 & 0.298 \\
    DBPedia & 0.750 & 0.697 & 0.622 & 0.511 \\
    \bottomrule
    \end{tabular}
\end{table}

Besides, Table \ref{tab3} shows the privacy budget amortization effect, in which the members is set $m=32$.
The range of $\|\bm{w}\|_{\infty}$ is $0.27-0.75$ over different datasets, which illustrates that although the privacy budget amortization effect exists, the attention weights are concentrated, the peak is far weaker than the uniform distribution (whose $\|\bm{w}\|_{\infty}=1/32\approx0.031$).

\begin{table*}[!t]
    \centering
    \small
    \caption{LD and AD over different datasets.}
    \label{tab2}
    \begin{tabular}{ccccccccccccccc}
    \toprule
    & & & \multicolumn{6}{c}{LD ($\epsilon$)} & \multicolumn{6}{c}{AD ($\epsilon$)} \\
    \cmidrule(lr){4-9} \cmidrule(lr){10-15}
    & & $h$ & 1.0 & 3.0 & 5.0 & 8.0 & 12.0 & 15.0 & 1.0 & 3.0 & 5.0 & 8.0 & 12.0 & 15.0 \\
    \midrule
    \multirow{12}{*}{SST-2} & \multirow{4}{*}{DP-Forward} & 1 & 0.140 & 0.095 & 0.084 & 0.090 & 0.107 & 0.119 & 0.0001 & 0.0019 & 0.0002 & 0.0012 & 0.0001 & 0.0011 \\
    & & 2 & 0.169 & 0.093 & 0.082 & 0.110 & 0.165 & 0.197 & 0.0029 & 0.0003 & 0.0016 & 0.0023 & 0.0003 & 0.0018 \\
    & & 4 & 0.111 & 0.061 & 0.096 & 0.161 & 0.257 & 0.310 & 0.0009 & 0.0007 & 0.0020 & 0.0002 & 0.0012 & 0.0004 \\
    & & 8 & 0.067 & 0.069 & 0.131 & 0.246 & 0.353 & 0.438 & 0.0020 & 0.0005 & 0.0019 & 0.0025 & 0.0007 & 0.0026 \\
    \addlinespace
    & \multirow{4}{*}{DPNR} & 1 & 0.100 & 0.185 & 0.155 & 0.115 & 0.086 & 0.065 & 0.0009 & 0.0038 & 0.0024 & 0.0004 & 0.0009 & 0.0018 \\
    & & 2 & 0.532 & 0.351 & 0.243 & 0.145 & 0.083 & 0.064 & 0.0062 & 0.0016 & 0.0001 & 0.0013 & 0.0006 & 0.0017 \\
    & & 4 & 0.477 & 0.335 & 0.241 & 0.153 & 0.102 & 0.080 & 0.0018 & 0.0013 & 0.0043 & 0.0008 & 0.0016 & 0.0013 \\
    & & 8 & 0.427 & 0.364 & 0.224 & 0.143 & 0.100 & 0.080 & 0.0001 & 0.0032 & 0.0007 & 0.0013 & 0.0008 & 0.0001 \\
    \addlinespace
    & \multirow{4}{*}{ScoreShield} & 1 & 0.280 & 0.337 & 0.409 & 0.563 & 0.885 & 1.132 & 0.0043 & 0.0008 & 0.0001 & 0.0033 & 0.0008 & 0.0003 \\
    & & 2 & 0.280 & 0.338 & 0.410 & 0.567 & 0.897 & 1.147 & 0.0007 & 0.0014 & 0.0035 & 0.0017 & 0.0015 & 0.0018 \\
    & & 4 & 0.280 & 0.337 & 0.411 & 0.568 & 0.898 & 1.150 & 0.0011 & 0.0013 & 0.0013 & 0.0022 & 0.0009 & 0.0070 \\
    & & 8 & 0.280 & 0.338 & 0.411 & 0.569 & 0.904 & 1.158 & 0.0004 & 0.0020 & 0.0060 & 0.0042 & 0.0034 & 0.0021 \\
    \midrule
    \multirow{12}{*}{AG News} & \multirow{4}{*}{DP-Forward} & 1 & 0.018 & 0.058 & 0.089 & 0.127 & 0.168 & 0.191 & 0.0002 & 0.0005 & 0.0009 & 0.0017 & 0.0014 & 0.0007 \\
    & & 2 & 0.287 & 0.181 & 0.135 & 0.173 & 0.224 & 0.254 & 0.0008 & 0.0000 & 0.0008 & 0.0001 & 0.0000 & 0.0009 \\
    & & 4 & 0.536 & 0.333 & 0.176 & 0.233 & 0.289 & 0.323 & 0.0001 & 0.0007 & 0.0004 & 0.0006 & 0.0002 & 0.0004 \\
    & & 8 & 0.525 & 0.479 & 0.314 & 0.392 & 0.458 & 0.496 & 0.0003 & 0.0006 & 0.0001 & 0.0012 & 0.0006 & 0.0012 \\
    \addlinespace
    & \multirow{4}{*}{DPNR} & 1 & 0.283 & 0.168 & 0.112 & 0.077 & 0.054 & 0.044 & 0.0007 & 0.0001 & 0.0001 & 0.0000 & 0.0000 & 0.0001 \\
    & & 2 & 0.442 & 0.269 & 0.161 & 0.117 & 0.082 & 0.059 & 0.0010 & 0.0004 & 0.0006 & 0.0000 & 0.0002 & 0.0002 \\
    & & 4 & 0.516 & 0.286 & 0.159 & 0.083 & 0.077 & 0.051 & 0.0004 & 0.0003 & 0.0005 & 0.0009 & 0.0003 & 0.0005 \\
    & & 8 & 0.519 & 0.310 & 0.186 & 0.089 & 0.047 & 0.040 & 0.0013 & 0.0017 & 0.0001 & 0.0003 & 0.0000 & 0.0005 \\
    \addlinespace
    & \multirow{4}{*}{ScoreShield} & 1 & 0.280 & 0.338 & 0.410 & 0.566 & 0.893 & 1.140 & 0.0001 & 0.0005 & 0.0001 & 0.0007 & 0.0000 & 0.0038 \\
    & & 2 & 0.280 & 0.338 & 0.411 & 0.568 & 0.899 & 1.148 & 0.0024 & 0.0001 & 0.0005 & 0.0020 & 0.0023 & 0.0008 \\
    & & 4 & 0.280 & 0.338 & 0.412 & 0.570 & 0.905 & 1.156 & 0.0002 & 0.0004 & 0.0010 & 0.0013 & 0.0012 & 0.0006 \\
    & & 8 & 0.280 & 0.338 & 0.412 & 0.571 & 0.909 & 1.162 & 0.0004 & 0.0019 & 0.0023 & 0.0019 & 0.0026 & 0.0006 \\
    \midrule
    \multirow{12}{*}{TREC} & \multirow{4}{*}{DP-Forward} & 1 & 0.135 & 0.091 & 0.085 & 0.100 & 0.133 & 0.155 & 0.0025 & 0.0073 & 0.0052 & 0.0053 & 0.0032 & 0.0045 \\
    & & 2 & 0.442 & 0.098 & 0.091 & 0.123 & 0.174 & 0.211 & 0.0019 & 0.0037 & 0.0011 & 0.0008 & 0.0001 & 0.0029 \\
    & & 4 & 0.114 & 0.084 & 0.108 & 0.180 & 0.251 & 0.276 & 0.0005 & 0.0010 & 0.0000 & 0.0016 & 0.0042 & 0.0000 \\
    & & 8 & 0.144 & 0.094 & 0.165 & 0.252 & 0.325 & 0.373 & 0.0003 & 0.0021 & 0.0049 & 0.0035 & 0.0035 & 0.0046 \\
    \addlinespace
    & \multirow{4}{*}{DPNR} & 1 & 0.133 & 0.211 & 0.161 & 0.138 & 0.097 & 0.079 & 0.0028 & 0.0022 & 0.0020 & 0.0016 & 0.0030 & 0.0000 \\
    & & 2 & 0.359 & 0.282 & 0.200 & 0.137 & 0.094 & 0.070 & 0.0062 & 0.0026 & 0.0011 & 0.0006 & 0.0007 & 0.0004 \\
    & & 4 & 0.344 & 0.307 & 0.201 & 0.139 & 0.098 & 0.081 & 0.0011 & 0.0052 & 0.0011 & 0.0008 & 0.0004 & 0.0026 \\
    & & 8 & 0.467 & 0.309 & 0.213 & 0.147 & 0.105 & 0.083 & 0.0006 & 0.0017 & 0.0075 & 0.0028 & 0.0014 & 0.0026 \\
    \addlinespace
    & \multirow{4}{*}{ScoreShield} & 1 & 0.280 & 0.339 & 0.411 & 0.567 & 0.900 & 1.149 & 0.0082 & 0.0082 & 0.0106 & 0.0078 & 0.0057 & 0.0016 \\
    & & 2 & 0.280 & 0.338 & 0.411 & 0.570 & 0.902 & 1.150 & 0.0050 & 0.0041 & 0.0031 & 0.0058 & 0.0005 & 0.0017 \\
    & & 4 & 0.280 & 0.338 & 0.411 & 0.570 & 0.904 & 1.155 & 0.0035 & 0.0056 & 0.0054 & 0.0028 & 0.0014 & 0.0035 \\
    & & 8 & 0.280 & 0.338 & 0.412 & 0.570 & 0.907 & 1.161 & 0.0048 & 0.0002 & 0.0031 & 0.0023 & 0.0033 & 0.0023 \\
    \midrule
    \multirow{12}{*}{DBPedia} & \multirow{4}{*}{DP-Forward} & 1 & 0.030 & 0.080 & 0.120 & 0.169 & 0.229 & 0.272 & 0.0003 & 0.0005 & 0.0005 & 0.0006 & 0.0009 & 0.0006 \\
    & & 2 & 0.142 & 0.107 & 0.160 & 0.225 & 0.297 & 0.345 & 0.0001 & 0.0004 & 0.0007 & 0.0008 & 0.0010 & 0.0012 \\
    & & 4 & 0.473 & 0.147 & 0.207 & 0.283 & 0.362 & 0.409 & 0.0001 & 0.0005 & 0.0006 & 0.0010 & 0.0015 & 0.0013 \\
    & & 8 & 0.754 & 0.202 & 0.269 & 0.348 & 0.433 & 0.483 & 0.0002 & 0.0004 & 0.0005 & 0.0005 & 0.0005 & 0.0006 \\
    \addlinespace
    & \multirow{4}{*}{DPNR} & 1 & 0.282 & 0.165 & 0.111 & 0.075 & 0.053 & 0.044 & 0.0002 & 0.0003 & 0.0002 & 0.0001 & 0.0001 & 0.0001 \\
    & & 2 & 0.141 & 0.254 & 0.177 & 0.116 & 0.083 & 0.068 & 0.0002 & 0.0000 & 0.0001 & 0.0001 & 0.0002 & 0.0001 \\
    & & 4 & 0.393 & 0.273 & 0.145 & 0.096 & 0.075 & 0.049 & 0.0002 & 0.0001 & 0.0000 & 0.0002 & 0.0001 & 0.0000 \\
    & & 8 & 0.520 & 0.279 & 0.166 & 0.076 & 0.041 & 0.039 & 0.0001 & 0.0001 & 0.0001 & 0.0000 & 0.0000 & 0.0001 \\
    \addlinespace
    & \multirow{4}{*}{ScoreShield} & 1 & 0.280 & 0.338 & 0.412 & 0.570 & 0.903 & 1.153 & 0.0005 & 0.0000 & 0.0001 & 0.0002 & 0.0004 & 0.0001 \\
    & & 2 & 0.280 & 0.338 & 0.412 & 0.570 & 0.905 & 1.155 & 0.0002 & 0.0002 & 0.0001 & 0.0001 & 0.0001 & 0.0001 \\
    & & 4 & 0.280 & 0.338 & 0.412 & 0.571 & 0.907 & 1.159 & 0.0005 & 0.0001 & 0.0002 & 0.0006 & 0.0002 & 0.0002 \\
    & & 8 & 0.280 & 0.338 & 0.412 & 0.571 & 0.909 & 1.163 & 0.0001 & 0.0003 & 0.0001 & 0.0003 & 0.0003 & 0.0009 \\
    \bottomrule
    \end{tabular}
\end{table*}

\section{Conclusion}\label{sec6}

In this paper, we study the input DP of modern LLMs, formulate PQDP and propose MDIP method to guarantee PQDP for softmax regression, the key of attention mechanism.
We bridge the input and output perturbation methods and prove that they are equivalent for the model release under our proposed MDIP algorithm, which could simultaneously protects the $d_{\mathcal{X}}$ privacy of the transmitted input.
Meanwhile, we discover model-dependent connections between MDIP and ICL, by introducing the Jacobain of the model, we propose the first non-exponential upper bound without dimension, radius and perturbation magnitude assumptions along with the first quantitative lower bound.
Besides, also inspired by MDIP, we bring randomness to ICL and analyze the distribution of label transformation under Gaussian, Laplace, and general isotropic settings.
Finally, we show that MDIP can be applied to protect the demonstration label DP of ICL, and propose the model-internal aggregation method to amortize the privacy budget.
Experimental results demonstrate input and output perturbations are equivalent for the released model under MDIP mechanism, and the perturbed input also shares the privacy property.
Moreover, our proposed ICL bounds under deterministic and random cases are validated, and the privacy budget dilution effect is shown by our proposed model-internal aggregation, although cannot achieve the best uniform flatten.
In the future, we would improve the $W_2$ bounds (which is loose in this paper), and study the connections between DP-SGD, random ICL, and PQDP.

% \section*{Acknowledgments}
% This work is supported in part by the Scientific Research Fund Project of the Department of Education of Yunnan Province (2026J2513), the Yunnan Key Laboratory of Smart City in Cyberspace Security (202105AG070010), National Natural Science Foundation of China (62576041, 62106257, and 62437001), and the Fundamental Research Funds for the Central Universities (2253500001 and 2251200169).

{\appendices
\section{Multi-Layer Attention}\label{secA}

In this section, we consider the multi-layer case with
\begin{equation}\label{eqA.1}
    q(\bm{i})=(f_L\circ f_{L-1}\circ\cdots f_1)(\bm{i}),
\end{equation}
in which $f_j$ denotes the $j$-th layer map.
In the following, we denote the activation after layer $j$ by $\bm{h_j}=f_j(\bm{h_{j-1}})$, for attention models, $f(\bm{h})=\mathcal{S}(\bm{K}\bm{W}\bm{h}/\sqrt{d})^\top\bm{V}$, in particular, $\bm{h_0}=\bm{i}$ and $q(\bm{i})=\bm{h_L}$, and we denote perturbed activations by $\bm{h_j}'$. 
Besides, we denote the Jacobian by $\bm{J}_q=\frac{\partial q(\bm{i})}{\partial\bm{i}}$, then MDIP under multi-layer cases is detailed in Algorithm \ref{algA.1}.

\begin{figure}[t]
\begin{algorithm}[H]
    \caption{MDIP for Softmax Regression (Multi-layer)}
    \label{algA.1}
    \begin{algorithmic}[1]
        \Require Query input $\bm{i}$; fixed model with logits $q(\bm{i})$; privacy budgets $\epsilon,\delta$
        \Ensure Perturbed output $\mathcal{S}(\bm{h_L}')$
        \State $\bm{h_j}\leftarrow f_j(\bm{h_{j-1}})$ with $\bm{h_0}=\bm{i}$
        \If{$\delta=0$}
            \State Sample $\bm{b}\sim \mathrm{Lap}(\lambda)$ with $\lambda$ given in Lemma \ref{lem4.1} (a)
        \ElsIf{$\delta>0$}
            \State Sample $\bm{b}\sim\mathcal{N}(0,\sigma^2\bm{I})$ with $\sigma$ given in Lemma \ref{lem4.1} (b)
        \EndIf
        \State Solve $q(\bm{i}+\bm{\beta})=q(\bm{i})+\bm{b}$
        \State $\bm{i_p}\leftarrow\bm{i}+\bm{\beta}$
        \State $\bm{h_j}'\leftarrow f_j(\bm{h_{j-1}}')$ with $\bm{h_0'}=\bm{i_p}$
        \State \Return $\mathcal{S}(\bm{h_L}')$
    \end{algorithmic}
\end{algorithm}
\end{figure}

Via the propagation theory, it is easy to follow that Algorithm \ref{algA.1} is $(\epsilon,\delta)$-DP, derived from Lemma \ref{lem4.1}.
The differences between Algorithms \ref{algA.1} and \ref{alg4.1} can be mainly listed by the following, caused by the non-linear property:
\begin{itemize}
    \item Algorithm \ref{algA.1} requires a forward pass and the original input $\bm{i}$ must be sent to the server.
    As a result, MDIP under the multi-layer case cannot deal with the untrusted server, the perturbed input $\bm{i_p}$ is an internal variable, the only release is the output $\mathcal{S}(\bm{h_L}')$.
    \item There is no closed-form solution for the equation given in line 7 under nonlinear cases.
    So we need to solve the equation via methods such as Newton iteration (initialized at $\bm{\beta_0}=\bm{J}^{+}\bm{b}$).
    Furthermore, if the returned approximate solution $\bm{\hat{\beta}}$ satisfies $\|q(\bm{i}+\bm{\hat{\beta}})-(q(\bm{i})+\bm{b})\|_2\leq\rho$ with tolerance $\rho$, then one can adjust the privacy curve accordingly by replacing $\Delta_1,\Delta_2$ by $\Delta_1+2\rho,\Delta_2+2\rho$, respectively \cite{casacuberta2022widespread}.
\end{itemize}

% \section{Additional Data}

}

\bibliographystyle{IEEEtran}
\bibliography{references}

@article{dwork2014the,
  author    = {Cynthia Dwork and Aaron Roth},
  title     = {The Algorithmic Foundations of Differential Privacy},
  journal   = {Foundations and Trends{\textregistered} in Theoretical Computer Science},
  pages     = {211--407},
  year      = {2014}
}

@inproceedings{backes2016membership,
  author    = {Michael Backes and Pascal Berrang and Mathias Humbert and Praveen Manoharan},
  title     = {Membership Privacy in MicroRNA-based Studies},
  booktitle = {Proceedings of the ACM SIGSAC Conference on Computer and Communications Security},
  pages     = {319--330},
  year      = {2016}
}

@inproceedings{jayaraman2019evaluating,
  author    = {Bargav Jayaraman and David Evans},
  title     = {Evaluating Differentially Private Machine Learning in Practice},
  booktitle = {28th USENIX Security Symposium},
  pages     = {1895--1912},
  year      = {2019}
}

@inproceedings{carlini2019the,
  author    = {Nicholas Carlini and Chang Liu and {\'{U}}lfar Erlingsson and Jernej Kos and Dawn Song},
  title     = {The Secret Sharer: Evaluating and Testing Unintended Memorization in Neural Networks},
  booktitle = {28th USENIX Security Symposium},
  pages     = {267--284},
  year      = {2019}
}

@inproceedings{kulynych2025unifying,
title={Unifying Re-Identification, Attribute Inference, and Data Reconstruction Risks in Differential Privacy},
author={Bogdan Kulynych and Juan Felipe Gomez and Georgios Kaissis and Jamie Hayes and Borja Balle and Flavio Calmon and Jean Louis Raisaro},
booktitle={The Thirty-ninth Annual Conference on Neural Information Processing Systems},
year={2025}
}

@article{zhang2025defending,
  author    = {Xiangfei Zhang and Qingchen Zhang},
  title     = {Defending against attacks in deep learning with differential privacy: a survey},
  journal   = {Artificial Intelligence Review},
  pages     = {347},
  year      = {2025}
}

@InProceedings{fukuchi2017differentially,
author="Fukuchi, Kazuto
and Tran, Quang Khai
and Sakuma, Jun",
title="Differentially Private Empirical Risk Minimization with Input Perturbation",
booktitle="Discovery Science",
year="2017",
pages="82--90"
}

@inproceedings{chen2025exploiting,
 author = {Chen, Du and Chua, Geoffrey A.},
 booktitle = {International Conference on Learning Representations},
 pages = {99344--99373},
 title = {Exploiting Hidden Symmetry to Improve Objective Perturbation for DP Linear Learners with a Nonsmooth L1-Norm},
 year = {2025}
}

@ARTICLE{gao2026a,
  author={Gao, Pengfei and Qin, Jiaohua and Xiang, Xuyu and Tan, Yun},
  journal={IEEE Transactions on Neural Networks and Learning Systems}, 
  title={A Quaternion Rotation-Enhanced Differential Privacy Framework for Image Privacy Protection}, 
  year={2026},
  pages={1-13}
}

@INPROCEEDINGS{duan2025analyzing,
  author={Duan, Jiawei and Hu, Haibo and Ye, Qingqing and Sun, Xinyue},
  booktitle={IEEE 41st International Conference on Data Engineering}, 
  title={Analyzing and Optimizing Perturbation of DP-SGD Geometrically}, 
  year={2025},
  pages={3439-3452}
}

@ARTICLE{liu2026differentially,
  author={Liu, Bing and Li, Dongxing and Chai, Li},
  journal={IEEE Transactions on Neural Networks and Learning Systems}, 
  title={Differentially Private Accelerated Distributed Algorithm for Aggregative Optimization}, 
  year={2026},
  pages={4813-4823}
}

@INPROCEEDINGS{gu2020providing,
  author={Gu, Xiaolan and Li, Ming and Xiong, Li and Cao, Yang},
  booktitle={IEEE 36th International Conference on Data Engineering}, 
  title={Providing Input-Discriminative Protection for Local Differential Privacy}, 
  year={2020},
  pages={505-516}
}

@ARTICLE{zhu2025numerical,
  author={Zhu, Youwen and Dai, Shibo and Zhang, Pengfei and Kuang, Xiqi},
  journal={IEEE Transactions on Knowledge and Data Engineering}, 
  title={Numerical Data Collection Under Input-Discriminative Local Differential Privacy}, 
  year={2025},
  pages={7346-7361}
}

@InProceedings{balle2018improving,
  title = 	 {Improving the Gaussian Mechanism for Differential Privacy: Analytical Calibration and Optimal Denoising},
  author =       {Balle, Borja and Wang, Yu-Xiang},
  booktitle = 	 {Proceedings of the 35th International Conference on Machine Learning},
  pages = 	 {394--403},
  year = 	 {2018}
}

@inproceedings{vaswani2017attention,
 author = {Vaswani, Ashish and Shazeer, Noam and Parmar, Niki and Uszkoreit, Jakob and Jones, Llion and Gomez, Aidan N and Kaiser, \L ukasz and Polosukhin, Illia},
 booktitle = {Advances in Neural Information Processing Systems},
 pages = {5998--6008},
 title = {Attention is All you Need},
 year = {2017}
}

@InProceedings{martins2016from,
  title = 	 {From Softmax to Sparsemax: A Sparse Model of Attention and Multi-Label Classification},
  author = 	 {Martins, Andre and Astudillo, Ramon},
  booktitle = 	 {Proceedings of The 33rd International Conference on Machine Learning},
  pages = 	 {1614--1623},
  year = 	 {2016}
}

@article{penrose1955a, 
title={A generalized inverse for matrices},
journal={Mathematical Proceedings of the Cambridge Philosophical Society}, 
author={Penrose, R.}, 
year={1955}, 
pages={406–413}
}

@book{horn2012matrix,
title={Matrix Analysis},
publisher={Cambridge University Press},
author={Horn, Roger A. and Johnson, Charles R.},
year={2012}
}

@book{golub2013matrix,
author = {Golub, Gene H. and Van Loan, Charles F.},
title = {Matrix Computations},
publisher = {Johns Hopkins University Press},
year = {2013}
}

@book{lorek2025lectures,
  title     = {Lectures on Monte Carlo Theory},
  author    = {Lorek, Pawe{\l} and Rolski, Tomasz},
  year      = {2025},
  publisher = {Springer Nature Switzerland}
}

@article{deng2026divergence,
title = {Divergence-private query release and high-dimensional mean estimation},
journal = {Statistics \& Probability Letters},
pages = {110918},
year = {2026},
author = {Fengnan Deng and Anand N. Vidyashankar}
}

@inproceedings{li2010optimizing,
author = {Li, Chao and Hay, Michael and Rastogi, Vibhor and Miklau, Gerome and McGregor, Andrew},
title = {Optimizing linear counting queries under differential privacy},
year = {2010},
pages = {123–134},
booktitle = {Proceedings of the Twenty-Ninth ACM SIGMOD-SIGACT-SIGART Symposium on Principles of Database Systems},
}

@InProceedings{chatzikokolakis2013broadening,
author="Chatzikokolakis, Konstantinos
and Andr{\'e}s, Miguel E.
and Bordenabe, Nicol{\'a}s Emilio
and Palamidessi, Catuscia",
title="Broadening the Scope of Differential Privacy Using Metrics",
booktitle="Privacy Enhancing Technologies",
year="2013",
pages="82--102"
}

@book{folland1999real,
    title     = {Real Analysis: Modern Techniques and Their Applications},
    author    = {Folland, Gerald B.},
    year      = {1999},
    publisher = {John Wiley \& Sons}
}

@article{zhao2022a,
author = {Zhao, Ying and Chen, Jinjun},
title = {A Survey on Differential Privacy for Unstructured Data Content},
year = {2022},
pages = {207:1--207:28},
journal = {ACM Computing Surveys}
}

@INPROCEEDINGS{mironov2017renyi,
  author={Mironov, Ilya},
  booktitle={IEEE 30th Computer Security Foundations Symposium}, 
  title={Rényi Differential Privacy}, 
  year={2017},
  pages={263-275}
}

@inproceedings{vinod2025invisibleink,
 author = {Vinod, Vishnu and Pillutla, Krishna and Guha Thakurta, Abhradeep},
 booktitle = {Advances in Neural Information Processing Systems},
 pages = {67254--67298},
 title = {InvisibleInk: High-Utility and Low-Cost Text Generation with Differential Privacy},
 year = {2025}
}

@inproceedings{li2024the,
 author = {Li, Shuai and Song, Zhao and Xia, Yu and Yu, Tong and Zhou, Tianyi},
 booktitle = {Advances in Neural Information Processing Systems},
 pages = {62584--62616},
 title = {The Closeness of In-Context Learning and Weight Shifting for Softmax Regression},
 year = {2024}
}

@article{nair2026softmax,
title={Softmax is \$1/2\$-Lipschitz: A tight bound across all \${\textbackslash}ell\_p\$ norms},
author={Pravin Nair},
journal={Transactions on Machine Learning Research},
year={2026}
}

@misc{gao2023in,
      title={In-Context Learning for Attention Scheme: from Single Softmax Regression to Multiple Softmax Regression via a Tensor Trick}, 
      author={Yeqi Gao and Zhao Song and Shenghao Xie},
      year={2023},
      eprint={2307.02419},
      archivePrefix={arXiv}
}

@InProceedings{kim2021the,
  title = 	 {The Lipschitz Constant of Self-Attention},
  author =       {Kim, Hyunjik and Papamakarios, George and Mnih, Andriy},
  booktitle = 	 {Proceedings of the 38th International Conference on Machine Learning},
  pages = 	 {5562--5571},
  year = 	 {2021}
}

@InProceedings{castin24how,
  title = 	 {How Smooth Is Attention?},
  author =       {Castin, Val\'{e}rie and Ablin, Pierre and Peyr\'{e}, Gabriel},
  booktitle = 	 {Proceedings of the 41st International Conference on Machine Learning},
  pages = 	 {5817--5840},
  year = 	 {2024}
}

@inproceedings{nikolaou2026language,
 author = {Nikolaou, Giorgos and Mencattini, Tommaso and Crisostomi, Donato and Santilli, Andrea and Panagakis, Yannis and Rodol\`{a}, Emanuele},
 booktitle = {International Conference on Learning Representations},
 pages = {57927--57984},
 title = {Language Models are Injective and Hence Invertible},
 year = {2026}
}

@Inbook{villani2009the,
author="Villani, C{\'e}dric",
title="The Wasserstein distances",
bookTitle="Optimal Transport: Old and New",
year="2009",
publisher="Springer Berlin Heidelberg",
pages="93--111"
}

@MISC{petersen2012the,
    author       = "K. B. Petersen and M. S. Pedersen",
    title        = "The Matrix Cookbook",
    year         = "2012",
    publisher    = "Technical University of Denmark"
}

@Inbook{kotz2001the,
author="Kotz, Samuel
and Kozubowski, Tomaz J.
and Podg{\'o}rski, Krzysztof",
title="Classical Symmetric Laplace Distribution",
bookTitle="The Laplace Distribution and Generalizations: A Revisit with Applications to Communications, Economics, Engineering, and Finance",
year="2001",
publisher="Birkh{\"a}user Boston",
pages="15--131"
}

@InProceedings{von2023transformers,
  title = 	 {Transformers Learn In-Context by Gradient Descent},
  author =       {Von Oswald, Johannes and Niklasson, Eyvind and Randazzo, Ettore and Sacramento, Joao and Mordvintsev, Alexander and Zhmoginov, Andrey and Vladymyrov, Max},
  booktitle = 	 {Proceedings of the 40th International Conference on Machine Learning},
  pages = 	 {35151--35174},
  year = 	 {2023}
}

@InProceedings{cohen2019certified,
  title = 	 {Certified Adversarial Robustness via Randomized Smoothing},
  author =       {Cohen, Jeremy and Rosenfeld, Elan and Kolter, Zico},
  booktitle = 	 {Proceedings of the 36th International Conference on Machine Learning},
  pages = 	 {1310--1320},
  year = 	 {2019}
}

@INPROCEEDINGS{lecuyer2019certified,
  author={Lecuyer, Mathias and Atlidakis, Vaggelis and Geambasu, Roxana and Hsu, Daniel and Jana, Suman},
  booktitle={IEEE Symposium on Security and Privacy}, 
  title={Certified Robustness to Adversarial Examples with Differential Privacy}, 
  year={2019},
  pages={656-672}
}

@ARTICLE{awais2025foundation,
  author={Awais, Muhammad and Naseer, Muzammal and Khan, Salman and Anwer, Rao Muhammad and Cholakkal, Hisham and Shah, Mubarak and Yang, Ming-Hsuan and Khan, Fahad Shahbaz},
  journal={IEEE Transactions on Pattern Analysis and Machine Intelligence}, 
  title={Foundation Models Defining a New Era in Vision: A Survey and Outlook}, 
  year={2025},
  pages={2245-2264}
}

@ARTICLE{liu2026homllm,
  author={Liu, Hai and Song, Yu and Liu, Tingting and Zheng, Hao and Chen, Lin and Zhang, Zhaoli and Li, You-Fu},
  journal={IEEE Transactions on Neural Networks and Learning Systems}, 
  title={HomLLM: Exploiting Semantic Homology Relationship for Fine-Grained Bird Image Classification via Large Language Models}, 
  year={2026},
  pages={1221-1235}
}

@ARTICLE{zhang2026from,
  author={Zhang, Duzhen and Li, Zhong-Zhi and Zhang, Ming-Liang and Zhang, Jiaxin and Liu, Zengyan and Yao, Yuxuan and Xu, Haotian and Zheng, Junhao and Chen, Xiuyi and Zhang, Yingying and Yin, Fei and Dong, Jiahua and Guo, Zhijiang and Song, Le and Liu, Cheng-Lin},
  journal={IEEE Transactions on Pattern Analysis and Machine Intelligence}, 
  title={From System 1 to System 2: A Survey of Reasoning Large Language Models}, 
  year={2026},
  pages={3335-3354}
}

@misc{openai2025gpt5,
  title        = {GPT-5 System Card},
  author       = {{OpenAI}},
  year         = {2025}
}

@misc{geminiteam2025gemini3,
  title        = {Gemini 3 Pro Model Card},
  author       = {{Gemini Team, Google DeepMind}},
  year         = {2025}
}

@InProceedings{he2025in,
  title = 	 {In-Context Linear Regression Demystified: Training Dynamics and Mechanistic Interpretability of Multi-Head Softmax Attention},
  author =       {He, Jianliang and Pan, Xintian and Chen, Siyu and Yang, Zhuoran},
  booktitle = 	 {Proceedings of the 42nd International Conference on Machine Learning},
  pages = 	 {22686--22742},
  year = 	 {2025}
}

@ARTICLE{tan2025hicl,
  author={Tan, Hanzhuo and Xu, Chunpu and Li, Jing and Zhang, Yuqun and Fang, Zeyang and Chen, Zeyu and Lai, Baohua},
  journal={IEEE Transactions on Neural Networks and Learning Systems}, 
  title={HICL: Hashtag-Driven In-Context Learning for Social Media Natural Language Understanding}, 
  year={2025},
  pages={7037-7050}
}

@ARTICLE{qi2026dcsam,
  author={Qi, Mengshi and Zhu, Pengfei and Li, Xiangtai and Bi, Xiaoyang and Qi, Lu and Ma, Huadong and Yang, Ming-Hsuan},
  journal={IEEE Transactions on Pattern Analysis and Machine Intelligence}, 
  title={DC-SAM: In-Context Segment Anything in Images and Videos via Dual Consistency}, 
  year={2026},
  pages={4642-4656}
}

@InProceedings{chen2025bypassing,
  title = 	 {Bypassing the Exponential Dependency: Looped Transformers Efficiently Learn In-context by Multi-step Gradient Descent},
  author =       {Chen, Bo and Li, Xiaoyu and Liang, Yingyu and Shi, Zhenmei and Song, Zhao},
  booktitle = 	 {Proceedings of The 28th International Conference on Artificial Intelligence and Statistics},
  pages = 	 {4447--4455},
  year = 	 {2025}
}

@InProceedings{wang2025on,
  title = 	 {On Understanding Attention-Based In-Context Learning for Categorical Data},
  author =       {Wang, Aaron T and Convertino, William and Cheng, Xiang and Henao, Ricardo and Carin, Lawrence},
  booktitle = 	 {Proceedings of the 42nd International Conference on Machine Learning},
  pages = 	 {62701--62728},
  year = 	 {2025}
}

@inproceedings{genewein2025understanding,
title={Understanding Prompt Tuning and In-Context Learning via Meta-Learning},
author={Tim Genewein and Li Kevin Wenliang and Jordi Grau-Moya and Anian Ruoss and Laurent Orseau and Marcus Hutter},
booktitle={The Thirty-ninth Annual Conference on Neural Information Processing Systems},
year={2025}
}

@inproceedings{thareja2026dp,
 author = {Thareja, Rushil and Nakov, Preslav and Vepakomma, Praneeth and Lukas, Nils},
 booktitle = {International Conference on Learning Representations},
 pages = {151088--151120},
 title = {DP-Fusion: Token-Level Differentially Private Inference for Large Language Models},
 year = {2026}
}

@inproceedings{lu2025bumblebee,
  author       = {Wen{-}jie Lu and
                  Zhicong Huang and
                  Zhen Gu and
                  Jingyu Li and
                  Jian Liu and
                  Cheng Hong and
                  Kui Ren and
                  Tao Wei and
                  Wenguang Chen},
  title        = {BumbleBee: Secure Two-party Inference Framework for Large Transformers},
  booktitle    = {32nd Annual Network and Distributed System Security Symposium},
  year         = {2025}
}

@inproceedings{amrita2026preempt,
  author       = {Amrita Roy Chowdhury and
                  David Glukhov and
                  Divyam Anshumaan and
                  Prasad Chalasani and
                  Nicolas Papernot and
                  Somesh Jha and
                  Mihir Bellare},
  title        = {Pr{\(\epsilon\)}{\(\epsilon\)}mpt: Sanitizing Sensitive Prompts for
                  LLMs},
  booktitle    = {33rd Annual Network and Distributed System Security Symposium},
  year         = {2026}
}

@inproceedings{zhang2025secure,
  author       = {Jiawen Zhang and
                  Xinpeng Yang and
                  Lipeng He and
                  Kejia Chen and
                  Wen{-}jie Lu and
                  Yinghao Wang and
                  Xiaoyang Hou and
                  Jian Liu and
                  Kui Ren and
                  Xiaohu Yang},
  title        = {Secure Transformer Inference Made Non-interactive},
  booktitle    = {32nd Annual Network and Distributed System Security Symposium},
  year         = {2025}
}

@inproceedings{wu2024privacy,
title={Privacy-Preserving In-Context Learning for Large Language Models},
author={Tong Wu and Ashwinee Panda and Jiachen T. Wang and Prateek Mittal},
booktitle={The Twelfth International Conference on Learning Representations},
year={2024}
}

@inproceedings{tang2024privacy,
title={Privacy-Preserving In-Context Learning with Differentially Private Few-Shot Generation},
author={Xinyu Tang and Richard Shin and Huseyin A Inan and Andre Manoel and Fatemehsadat Mireshghallah and Zinan Lin and Sivakanth Gopi and Janardhan Kulkarni and Robert Sim},
booktitle={The Twelfth International Conference on Learning Representations},
year={2024}
}

@inproceedings{zheng2024locally,
    title = "Locally Differentially Private In-Context Learning",
    author = "Zheng, Chunyan  and
      Sun, Keke  and
      Zhao, Wenhao  and
      Zhou, Haibo  and
      Jiang, Lixing  and
      Song, Shaoyang  and
      Zhou, Chunlai",
    booktitle = "Proceedings of the Joint International Conference on Computational Linguistics, Language Resources and Evaluation",
    year = "2024",
    pages = "10686--10697"
}

@article{zhang2026an,
  author       = {Zhang Xiangfei and
                  Qingchen Zhang},
  title        = {An output perturbation method based on few-shot learning with data
                  augmentation for lung cancer classification},
  journal      = {Engineering Applications of Artificial Intelligence},
  pages        = {113804},
  year         = {2026}
}

@ARTICLE{jin2025privacy,
  author={Jin, Shuaifan and Pang, Xiaoyi and Wang, Zhibo and Wang, He and Du, Jiacheng and Hu, Jiahui and Ren, Kui},
  journal={IEEE Transactions on Networking}, 
  title={Privacy-Preserving LLM Embedding Transmission for End-Cloud Collaboration}, 
  year={2026},
  pages={6938-6953}
}

@inproceedings{wang2026privacy,
author = {Wang, Haoran and Xu, Xiongxiao and Huang, Baixiang and Shu, Kai},
title = {Privacy-Aware Decoding: Mitigating Privacy Leakage of Large Language Models in Retrieval-Augmented Generation},
year = {2026},
booktitle = {Proceedings of the 32nd ACM SIGKDD Conference on Knowledge Discovery and Data Mining V.2},
pages = {4870–4881}
}

@inproceedings{min2022rethinking,
    title = "Rethinking the Role of Demonstrations: What Makes In-Context Learning Work?",
    author = "Min, Sewon  and
      Lyu, Xinxi  and
      Holtzman, Ari  and
      Artetxe, Mikel  and
      Lewis, Mike  and
      Hajishirzi, Hannaneh  and
      Zettlemoyer, Luke",
    booktitle = "Proceedings of the Conference on Empirical Methods in Natural Language Processing",
    year = "2022",
    pages = "11048--11064"
}

@inproceedings{rubin2022learning,
    title = "Learning To Retrieve Prompts for In-Context Learning",
    author = "Rubin, Ohad  and
      Herzig, Jonathan  and
      Berant, Jonathan",
    booktitle = "Proceedings of the Conference of the {N}orth {A}merican Chapter of the {A}ssociation for {C}omputational {L}inguistics: Human Language Technologies",
    year = "2022",
    pages = "2655--2671"
}

@inproceedings{tarzanagh2023transformers,
title={Transformers as Support Vector Machines},
author={Davoud Ataee Tarzanagh and Yingcong Li and Christos Thrampoulidis and Samet Oymak},
booktitle={NeurIPS Workshop on Mathematics of Modern Machine Learning},
year={2023}
}

@InProceedings{zhang2025what,
  title = 	 {What and How does In-Context Learning Learn? Bayesian Model Averaging, Parameterization, and Generalization},
  author =       {Zhang, Yufeng and Zhang, Fengzhuo and Yang, Zhuoran and Wang, Zhaoran},
  booktitle = 	 {Proceedings of The 28th International Conference on Artificial Intelligence and Statistics},
  pages = 	 {1684--1692},
  year = 	 {2025}
}

@inproceedings{bhusal2026privacy,
title={Privacy Preserving In-Context-Learning Framework for Large Language Models}, 
booktitle={Proceedings of the AAAI Conference on Artificial Intelligence},
author={Bhusal, Bishnu and Acharya, Manoj and Kaur, Ramneet and Samplawski, Colin and Roy, Anirban and Cobb, Adam D. and Chadha, Rohit and Jha, Susmit}, 
year={2026}, 
pages={35303–35312}
}

@misc{flemings2025differentially,
      title={Differentially Private In-context Learning via Sampling Few-shot Mixed with Zero-shot Outputs}, 
      author={James Flemings and Haosheng Gan and Hongyi Li and Meisam Razaviyayn and Murali Annavaram},
      year={2025},
      eprint={2501.19287},
      archivePrefix={arXiv}
}

@inproceedings{socher2013recursive,
    title = "Recursive Deep Models for Semantic Compositionality Over a Sentiment Treebank",
    author = "Socher, Richard  and
      Perelygin, Alex  and
      Wu, Jean  and
      Chuang, Jason  and
      Manning, Christopher D.  and
      Ng, Andrew  and
      Potts, Christopher",
    booktitle = "Proceedings of the Conference on Empirical Methods in Natural Language Processing",
    year = "2013",
    pages = "1631--1642",
}

@article{zhang2015Character,
  title={Character-level Convolutional Networks for Text Classification},
  author={Xiang Zhang and Junbo Zhao and Yann LeCun},
  journal={Proceedings of the 29th International Conference on Neural Information Processing Systems},
  year={2015},
  pages={649-657}
}

@inproceedings{li2002learning,
author = {Li, Xin and Roth, Dan},
title = {Learning question classifiers},
year = {2002},
booktitle = {Proceedings of the 19th International Conference on Computational Linguistics},
pages = {1–7}
}

@InProceedings{auer2007dbpedia,
author="Auer, S{\"o}ren
and Bizer, Christian
and Kobilarov, Georgi
and Lehmann, Jens
and Cyganiak, Richard
and Ives, Zachary",
title="DBpedia: A Nucleus for a Web of Open Data",
booktitle="The Semantic Web",
year="2007",
pages="722--735"
}

@inproceedings{wang2020minilm,
 author = {Wang, Wenhui and Wei, Furu and Dong, Li and Bao, Hangbo and Yang, Nan and Zhou, Ming},
 booktitle = {Advances in Neural Information Processing Systems},
 pages = {5776--5788},
 title = {MiniLM: Deep Self-Attention Distillation for Task-Agnostic Compression of Pre-Trained Transformers},
 year = {2020}
}

@inproceedings{chanyaswad2018mvg,
author = {Chanyaswad, Thee and Dytso, Alex and Poor, H. Vincent and Mittal, Prateek},
title = {MVG Mechanism: Differential Privacy under Matrix-Valued Query},
year = {2018},
booktitle = {Proceedings of the ACM SIGSAC Conference on Computer and Communications Security},
pages = {230–246}
}

@inproceedings{phan2019heterogeneous,
author = {Phan, NhatHai and Vu, Minh N. and Liu, Yang and Jin, Ruoming and Dou, Dejing and Wu, Xintao and Thai, My T.},
title = {Heterogeneous Gaussian mechanism: preserving differential privacy in deep learning with provable robustness},
year = {2019},
booktitle = {Proceedings of the 28th International Joint Conference on Artificial Intelligence},
pages = {4753–4759}
}

@inproceedings{du2023dp,
author = {Du, Minxin and Yue, Xiang and Chow, Sherman S. M. and Wang, Tianhao and Huang, Chenyu and Sun, Huan},
title = {DP-Forward: Fine-tuning and Inference on Language Models with Differential Privacy in Forward Pass},
year = {2023},
booktitle = {Proceedings of the ACM SIGSAC Conference on Computer and Communications Security},
pages = {2665–2679}
}

@inproceedings{lyu2020differentially,
    title = "Differentially Private Representation for {NLP}: Formal Guarantee and An Empirical Study on Privacy and Fairness",
    author = "Lyu, Lingjuan  and
      He, Xuanli  and
      Li, Yitong",
    booktitle = "Findings of the {A}ssociation for {C}omputational {L}inguistics: {EMNLP}",
    year = "2020",
    pages = "2355--2365"
}

@InProceedings{mai2024split,
  title = 	 {Split-and-Denoise: Protect large language model inference with local differential privacy},
  author =       {Mai, Peihua and Yan, Ran and Huang, Zhe and Yang, Youjia and Pang, Yan},
  booktitle = 	 {Proceedings of the 41st International Conference on Machine Learning},
  pages = 	 {34281--34302},
  year = 	 {2024}
}

@inproceedings{cheng2025remoterag,
    title = "{R}emote{RAG}: A Privacy-Preserving {LLM} Cloud {RAG} Service",
    author = "Cheng, Yihang  and
      Zhang, Lan  and
      Wang, Junyang  and
      Yuan, Mu  and
      Yao, Yunhao",
    booktitle = "Findings of the {A}ssociation for {C}omputational {L}inguistics: {ACL}",
    year = "2025",
    pages = "3820--3837"
}

@misc{razeghi2026scoreshield,
      title={ScoreShield: Differentially Private Release of Similarity Scores}, 
      author={Behrooz Razeghi and Parsa Rahimi},
      year={2026},
      eprint={2607.25041},
      archivePrefix={arXiv}
}

@misc{chen2024training,
      title={Training Dynamics of Multi-Head Softmax Attention for In-Context Learning: Emergence, Convergence, and Optimality}, 
      author={Siyu Chen and Heejune Sheen and Tianhao Wang and Zhuoran Yang},
      year={2024},
      eprint={2402.19442},
      archivePrefix={arXiv}
}

@inproceedings{casacuberta2022widespread,
author = {Casacuberta, S{\'i}lvia and Shoemate, Michael and Vadhan, Salil and Wagaman, Connor},
title = {Widespread Underestimation of Sensitivity in Differentially Private Libraries and How to Fix It},
year = {2022},
booktitle = {Proceedings of the ACM SIGSAC Conference on Computer and Communications Security},
pages = {471–484}
}

\vfill

\end{document}